%% file: arxiv.tex
\documentclass[11pt]{article}

\usepackage[preprint]{acl}

\usepackage{times}
\usepackage{latexsym}
\usepackage[T1]{fontenc}
\usepackage[utf8]{inputenc}
\usepackage{microtype}

\usepackage{amsmath}
\usepackage{amssymb}
\usepackage{graphicx}
\usepackage{booktabs}
\usepackage{array}
\usepackage{multirow}
\usepackage{makecell}
\usepackage{xcolor}
\usepackage{colortbl}
\usepackage{pifont}
\usepackage{enumitem}
\usepackage{stfloats}
\usepackage{etoolbox}
\usepackage{placeins}
\usepackage{longtable}

\newcommand{\bench}{Cine\-Code\-Bench}
\newcommand{\cmark}{\textcolor{teal!80!black}{\ding{51}}}
\newcommand{\xmark}{\textcolor{gray!55}{\ding{55}}}
\newcommand{\abstractcode}{\par\vspace{4pt}\noindent\mbox{{\small\textbf{Code:}}\,{\fontsize{6.5pt}{9pt}\selectfont\url{https://github.com/hxyyyds/CineCodeBench}}}\par}
\newcommand{\beforelimitations}{}
\makeatletter
\renewenvironment{abstract}{%
  \begin{center}\large\textbf{\abstractname}\end{center}%
  \begingroup\leftskip=0.6cm\rightskip=0.6cm\noindent\@setsize\normalsize{12pt}\xpt\@xpt\ignorespaces
}{\par\endgroup\vspace{6pt}}
\makeatother
\title{\bench{}: A Fine-Grained, Checklist-Grounded Benchmark for Programmatic Video Recreation and Controlled Adaptation}

\author{
  Xingyang He$^{1,2}$,\quad
  Pengyu Wang$^{3}$,\quad
  Changtai Zhu$^{4}$,\quad
  Jie Liu$^{4}$,\\[2pt]
  \bfseries Pengfei Wang$^{3}$,\quad
  Jijun Cheng$^{2,3}$,\quad
  Jie Liu$^{1\dagger}$,\quad
  Xipeng Qiu$^{2,3\dagger}$\\[5pt]
  {\normalsize\normalfont $^{1}$College of Artificial Intelligence, Nankai University\quad $^{2}$Shanghai Innovation Institute}\\[1pt]
  {\normalsize\normalfont $^{3}$Fudan University\quad $^{4}$MOSS Intelligence}\\[3pt]
  {\footnotesize\normalfont\texttt{xingyanghe@mail.nankai.edu.cn},\; \texttt{pywang24@m.fudan.edu.cn},\; \texttt{ctzhu@moss.cn},\; \texttt{liujie@moss.cn}}\\
  {\footnotesize\normalfont\texttt{26113050133@m.fudan.edu.cn},\; \texttt{jjcheng25@m.fudan.edu.cn},\; \texttt{jliu@nankai.edu.cn},\; \texttt{xpqiu@fudan.edu.cn}}
}

\makeatletter
\newcommand{\setfigcap}{\def\@captype{figure}}
\newcommand{\settabcap}{\def\@captype{table}}
\AtBeginDocument{%
  \apptocmd{\@maketitle}{%
    \vspace{-4pt}
    \begin{center}
      \def\@captype{figure}%
      \includegraphics[width=1\textwidth]{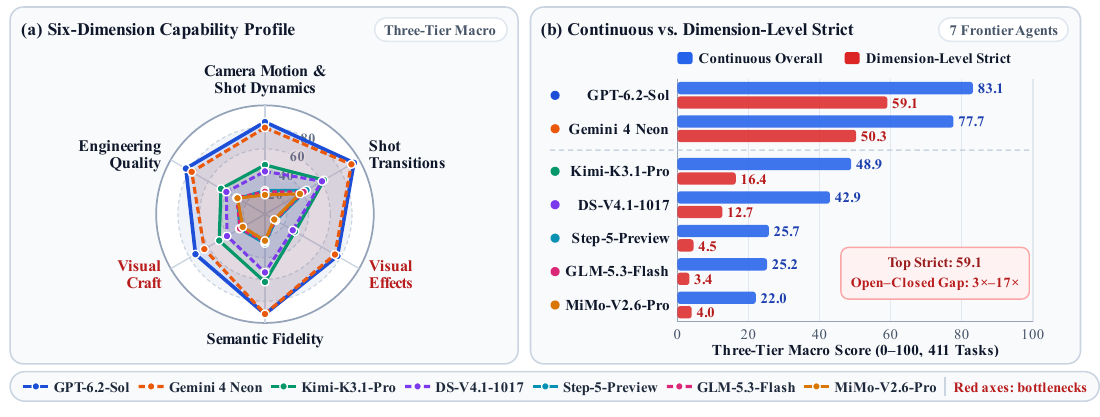}
      \vspace{-4pt}
      \caption{\textbf{Headline results across seven frontier agents.} (a)~Three-tier macro scores showing universal Visual Effects difficulty, proprietary Visual Craft limits, and open-weight Camera Motion \& Shot Dynamics collapse (DS-V4.1-1017 = DeepSeek-V4.1-Flash-1017). (b)~Continuous vs.\ dimension-level strict scores.}
      \label{fig:headline}
    \end{center}
    \vspace{4pt}
  }{}{}%
}
\makeatother

\begin{document}
\maketitle
\begin{NoHyper}%
\begingroup
\renewcommand\thefootnote{\ensuremath{\dagger}}%
\footnotetext{Corresponding authors.}%
\endgroup
\end{NoHyper}%

\input{body}

\end{document}

%% file: body.tex
\begin{abstract}
Coding agents can now write code to render playable videos, yet do they master dynamic visual direction or merely assemble animated slideshows? We introduce \bench{}, built from 137 clips, 411 aligned tasks, and 16,923 verifiable checks. Across prompt-guided recreation, pure-video recreation, and controlled theme adaptation, it evaluates six complementary dimensions spanning choreography, semantics, and rendering quality. Among seven frontier agents, even the strongest reaches only 59.1 under dimension-level strict scoring, while visual effects remain the hardest checklist dimension under continuous scoring. Diagnostic analysis reveals heavy open-weight reliance on explicit text guidance. Removing text sharply degrades pure-video recreation; even during adaptation, open-weight models follow explicit replacement rules well yet struggle with visual alignment and motion choreography from frames. Auditing the trajectories of all 2,772 verified runs shows that they do inspect rendered frames and pick suitable rendering tools. Yet they struggle to turn visual flaws into code fixes, and still lack continuous motion modeling and visual craft inside those tools. Cross-judge and human blind audits at 95.9\% agreement confirm protocol reliability.
\abstractcode
\end{abstract}

\section{Introduction}
\label{sec:intro}

Multimodal large language models and coding agents are rapidly moving beyond static front-end generation~\citep{si2025design2code} into programmatic video synthesis~\citep{chen2026code2video,diao2026vibevideobench,chen2026code2videocompass,frontiervideo2026}. In this paradigm, agents write executable code with libraries such as Canvas, Three.js, or Manim to render playable videos. Compared with pixel-based video generators, programmatic synthesis gives precise control over spatial layout and timing while yielding editable, reusable code.

Yet rendering a playable video does not equal mastering motion design. Under fine-grained choreography, current agents routinely show three defects missed by coarse scoring. First, motion degrades into pseudo-animation built from sequential fades or rigid shifts. Second, planned wipes, occlusions, and match cuts collapse into hard cuts. Third, semantic shortcuts match only a rough topic while dropping parallax, dynamic effects, and text.

\begin{figure*}[t]
  \centering
  \includegraphics[width=0.95\textwidth]{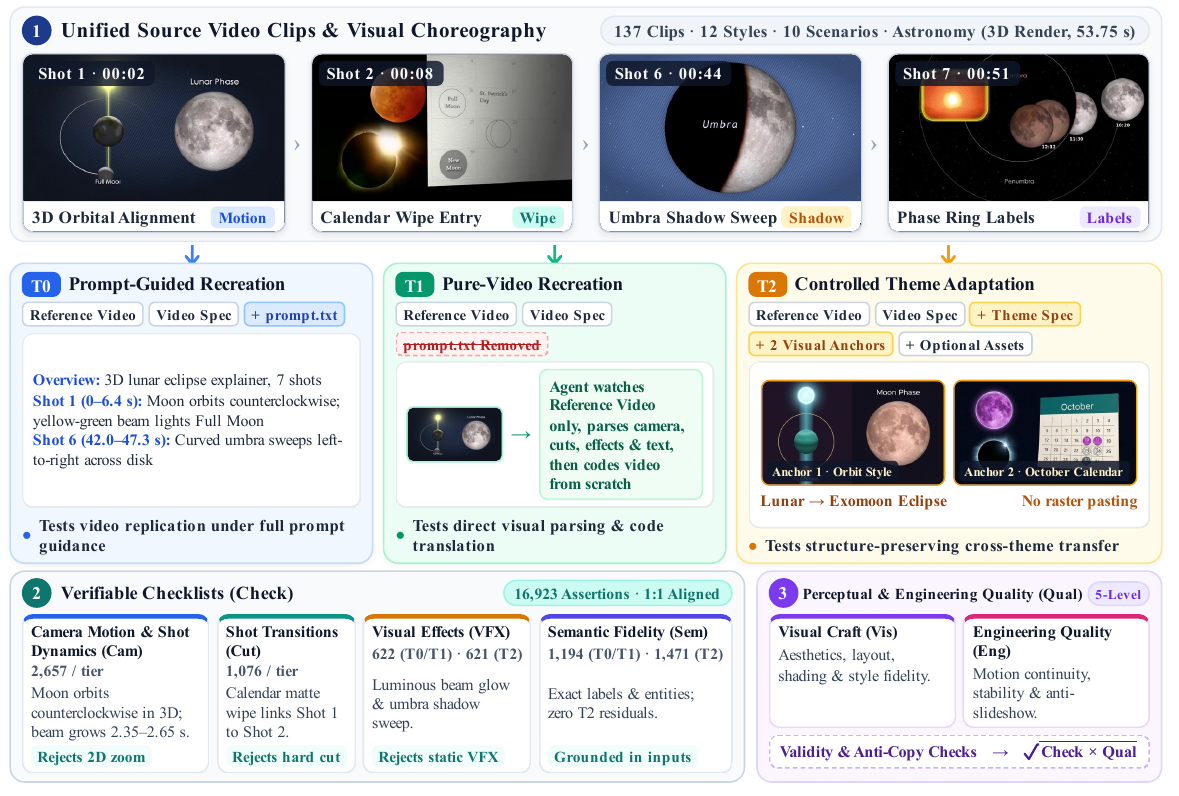}
  \caption{\textbf{Overview of \bench{}.} Top: reference keyframes spanning camera motion and shot dynamics, shot transitions, visual effects, and semantic fidelity. Middle: prompt-guided recreation, pure-video recreation, and controlled theme adaptation. Bottom: six complementary evaluation dimensions.}
  \label{fig:teaser}
\end{figure*}

Existing programmatic video benchmarks~\citep{chen2026code2video,mahbub2026datareel,ji2026animation2code,chen2026code2videocompass,diao2026vibevideobench,frontiervideo2026} face three limitations when diagnosing these failures. First, coarse scores and simple averages invite gaming, allowing polished slideshows or crude but flicker-free clips to score well. Second, single-input tasks confound failure causes across video understanding, code synthesis, and controlled adaptation. Third, unconstrained vision--language model (VLM) judges drift toward subjective impressions and diverge across judge models without verifiable checklists~\citep{zheng2023judging}.

To address these gaps, we introduce \bench{}, a fine-grained benchmark for programmatic video recreation and controlled adaptation covering 137 clips across 12 visual styles and 10 application scenarios (Figure~\ref{fig:teaser}). Each clip yields three aligned tiers: prompt-guided recreation (T0), pure-video recreation (T1), and controlled theme adaptation (T2). Together, they test guided replication, native visual parsing without prompt guidance, and structure-preserving theme transfer. Through a collaborative pipeline combining multi-agent synthesis, dual-model cross-audit, and human adjudication, we extract visual details from each clip to author recreation checklists. We then lock core adaptation checks one-to-one while adding adaptation-specific semantic checks, ensuring every criterion follows uniquely from the clip and given inputs. Evaluation spans six complementary dimensions: 16,923 verifiable checks measure camera motion and shot dynamics (Cam), shot transitions (Cut), visual effects (VFX), and semantic fidelity (Sem). Two independent audits rate visual craft (Vis) and engineering quality (Eng) under geometric-mean and dimension-level strict scoring.

We evaluate and diagnose seven frontier coding agents (Figure~\ref{fig:headline}). Under continuous scoring, VFX is the hardest checklist dimension for every model, while Vis constrains proprietary leaders. Open-weight models rely heavily on explicit text guidance: removing prompts sharply degrades T1. Even in T2, they follow explicit replacement rules well yet lag in visual alignment, spatial verification, and continuous motion from frames. Analyzing trajectories, fine-grained checks, and rendering library choices across all 2,772 verified runs shows that open-weight agents do inspect rendered frames and choose 3D engines. Instead, they struggle to translate visual flaws into code fixes and lack continuous motion modeling and 3D craft inside those tools. Cross-judge ranking consistency and 95.9\% human agreement confirm these results with no overall lenient bias.

Our contributions are summarized as follows:
\begin{itemize}[leftmargin=1.1em, itemsep=0pt, topsep=1pt]
  \item \textbf{Three-Tier Diagnostic Tasks.} We derive three aligned tasks from 137 diverse clips to separate guided replication, unguided visual parsing, and controlled theme transfer under a unified scale.
  \item \textbf{Human--AI Construction Pipeline.} We combine multi-agent synthesis, dual-model cross-audit, and human adjudication to build aligned checklists grounded in task inputs.
  \item \textbf{Six-Dimension Evaluation Protocol.} We pair 16,923 verifiable checks with independent visual and engineering audits via geometric-mean and dimension-level strict scoring to block shortcuts.
  \item \textbf{Frontier Evaluation and Gap Diagnosis.} We evaluate seven agents, pinpoint open--closed bottlenecks via trajectories, fine-grained checks, and library choices, and back all results with judge and human audits.
\end{itemize}

\section{Related Work}
\label{sec:related}

\begin{table*}[t]
  \centering
  \footnotesize
  \renewcommand{\arraystretch}{0.95}
  \setlength{\tabcolsep}{2.0pt}
  \begin{tabular}{@{}lcccccccr@{}}
    \toprule
    \textbf{Benchmark} & \makecell{\textbf{Iter.}\\\textbf{Debug}} & \makecell{\textbf{Tool-}\\\textbf{Agnostic}} & \makecell{\textbf{Ref.}\\\textbf{Video}} & \makecell{\textbf{Prompt}\\\textbf{Removal}} & \makecell{\textbf{Theme}\\\textbf{Adapt.}} & \makecell{\textbf{Verif.}\\\textbf{Checks}} & \makecell{\textbf{Cam \&}\\\textbf{VFX Split}} & \textbf{Scale} \\
    \midrule
    MMMC~\citep{chen2026code2video} & \cmark & \xmark & \xmark & \xmark & \xmark & \xmark & \xmark & STEM clips \\
    DataReel~\citep{mahbub2026datareel} & \cmark & \xmark & \xmark & \xmark & \xmark & \xmark & \xmark & 328 reels \\
    MaLiang-Harness~\citep{zhao2026maliang} & \cmark & \cmark & \xmark & \xmark & \xmark & \xmark & \xmark & 13 clips \\
    Animation2Code~\citep{ji2026animation2code} & \cmark & \xmark & \cmark & \xmark & \xmark & \xmark & \xmark & Web animations \\
    Code2Video-Compass~\citep{chen2026code2videocompass} & \xmark & \xmark & \cmark & \xmark & \xmark & \cmark & \xmark & 2,104 tasks \\
    VibeVideoBench~\citep{diao2026vibevideobench} & \cmark & \cmark & \xmark & \xmark & \xmark & \cmark & \xmark & 239 tasks \\
    FrontierVideo~\citeyearpar{frontiervideo2026} & \cmark & \xmark & \cmark & \xmark & \xmark & \xmark$^\dagger$ & \xmark & 100 tasks \\
    \midrule
    \textbf{\bench{} (Ours)} & \cmark & \cmark & \cmark & \cmark & \cmark & \cmark & \cmark & \textbf{411 tasks} \\
    \bottomrule
  \end{tabular}
  \caption{\textbf{Comparison with programmatic video benchmarks.} \textit{Iter.\ Debug}: multi-turn debugging; \textit{Tool-Agnostic}: unrestricted libraries; \textit{Ref.\ Video}: video-to-code recreation; \textit{Prompt Removal} / \textit{Theme Adapt.}: paired ablation and transfer; \textit{Verif.\ Checks}: binary checks ($^\dagger$screenplay questions on creation track only); \textit{Cam \& VFX Split}: dedicated Cam and VFX axes.}
  \label{tab:comparison}
\end{table*}

\paragraph{Programmatic Video Synthesis and Visual-to-Code Benchmarks.}
Visual-to-code benchmarks expanded from static GUIs~\citep{beltramelli2018pix2code,si2025design2code} and scientific charts~\citep{yang2025chartmimic,wu2025plot2code} to programmatic video, while sandboxed coding suites~\citep{jimenez2024swebench} and self-debugging studies~\citep{chen2024selfdebug,huang2024selfcorrect} clarify the value and limits of iterative repair. Early video suites include MMMC~\citep{chen2026code2video}, DataReel~\citep{mahbub2026datareel}, and Animation2Code~\citep{ji2026animation2code}. Recent general benchmarks broaden this scope: MaLiang-Harness targets text-driven motion code~\citep{zhao2026maliang}; Code2Video-Compass spans 2,104 tasks from 573 videos across text, image, and video inputs via one-shot generation without debugging~\citep{chen2026code2videocompass}; VibeVideoBench tests 239 sandboxed audio-bearing tasks~\citep{diao2026vibevideobench}; and FrontierVideo pairs object contracts with screenplay questions across 100 tasks~\citep{frontiervideo2026}. As \mbox{Table~\ref{tab:comparison}} summarizes, prior suites trade off execution freedom, controlled diagnosis, and fine-grained motion checks, either restricting tools and turns or omitting matched prompt-removal and structure-locked adaptation. \bench{} unites tool-agnostic sandbox execution, three aligned tiers over 137 shared clips, and itemized motion-aware evaluation.

\paragraph{Fine-Grained Video Evaluation and Checklist-Grounded Judging.}
In video understanding, MVBench~\citep{li2024mvbench}, TempCompass~\citep{liu2024tempcompass}, and Video-MME~\citep{fu2025videomme} test multimodal temporal perception without executable synthesis. For pixel-space video generation, EvalCrafter~\citep{liu2024evalcrafter}, VBench-2.0~\citep{zheng2025vbench2}, VisionReward~\citep{xu2026visionreward}, MJ-Video~\citep{tong2025mjvideo}, and CameraBench~\citep{lin2025camerabench} decompose aesthetics and motion but omit slideshow, anti-copy, and controlled adaptation safeguards for coding agents. Drawing on classical animation principles~\citep{lasseter1987principles} and itemized checklist evaluation~\citep{min2023factscore,qin2024infobench,lin2025wildbench}, which mitigates position bias, self-preference, and variance in open-ended judges~\citep{zheng2023judging}, \bench{} brings verifiable checks into six-dimension programmatic video evaluation via geometric mean and judge audits.

\section{\bench{}}
\label{sec:benchmark}

\subsection{Task Design}
\label{sec:tiers}

To separate distinct model skills under a unified scale, we derive three aligned tasks from each of the 137 video clips (Figure~\ref{fig:teaser}; full instructions and complete cases appear in Appendix~\ref{app:example}). \textit{T0} provides the reference video and a detailed prompt guide (\textit{prompt.txt}). It measures video replication under full textual guidance. \textit{T1} removes \textit{prompt.txt} and supplies only the reference video. It directly tests how well an agent parses dynamic visual choreography from raw frames and translates it into code. \textit{T2} pairs the reference video with a theme replacement specification and two target-style visual anchors. Information and product clips also include code-readable structured assets. This tier tests cross-theme content reconstruction while preserving the original shot structure and motion mechanics.

\begin{figure*}[t]
  \centering
  \includegraphics[width=0.95\textwidth]{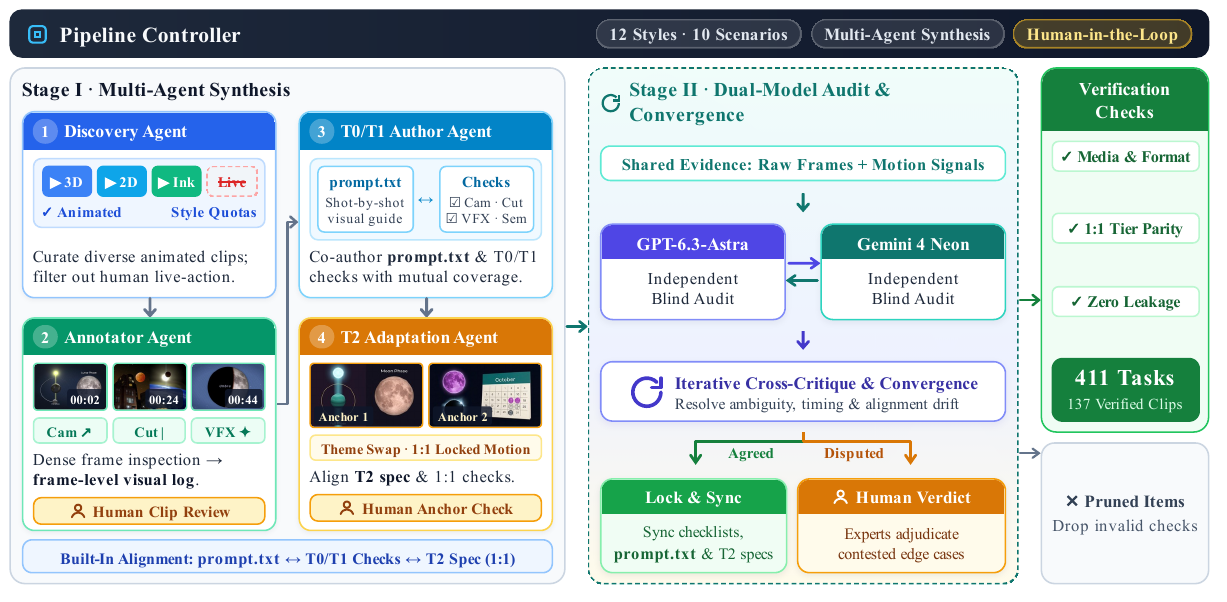}
  \caption{\textbf{Human--AI collaborative task construction pipeline.} Stage~I synthesizes aligned T0/T1/T2 tasks with human checks; Stage~II pairs blind auditors for iterative cross-critique, adjudication, and automated verification.}
  \label{fig:pipeline}
\end{figure*}

\subsection{Human--AI Collaborative Synthesis}
\label{sec:pipeline}

Authoring tens of thousands of frame-level checks cannot scale manually, yet single-model generation often hallucinates visual details and drifts across tiers. We therefore design a two-stage human--AI collaborative pipeline (Figure~\ref{fig:pipeline}). In \textit{Stage~I (Multi-Agent Synthesis and Alignment)}, a pipeline controller balances quotas across 12 visual styles and 10 scenarios while chaining four specialized agents: Discovery, Annotator, T0/T1 Author, and T2 Adaptation. Human checkpoints vet borderline clips and verify target anchors. Strict alignment rules govern synthesis. T0 checklists match every requirement in \textit{prompt.txt}, and T1 shares the exact same checklists. In T2, camera, transition, VFX, and core semantic items lock one-to-one with T0/T1 in timing, motion mechanics, and rigor, omitting only one source-only VFX item while mapping source entities to target objects and adding zero-residual and asset checks where needed. Every T2 check thus follows uniquely from the reference clip, theme specification, visual anchors, and optional assets, with no hidden criteria.

\textit{Stage~II (Dual-Model Blind Audit and Iterative Convergence)} removes residual timing offsets and motion misreads left by single-pass synthesis. Deterministic video analysis first extracts exact cut timestamps, frame-difference curves, and optical-flow motion signals as an objective baseline. Two heterogeneous models, GPT-6.3-Astra and Gemini~4~Neon, then independently audit every draft item against raw frames and motion signals for visual truth and cross-tier alignment. Agreed items lock immediately, while disputed items enter \textit{iterative cross-critique}: anonymized verdicts and frame evidence are swapped across rounds until both auditors re-check the frames and converge, automatically syncing edits across checklists, \textit{prompt.txt}, and T2 specs. Persistent boundary disputes escalate to human experts, and pre-release checks verify all 411 tasks (Appendices~\ref{app:ablations} and~\ref{app:sanitization}).

\begin{figure*}[t]
  \centering
  \includegraphics[width=0.95\textwidth]{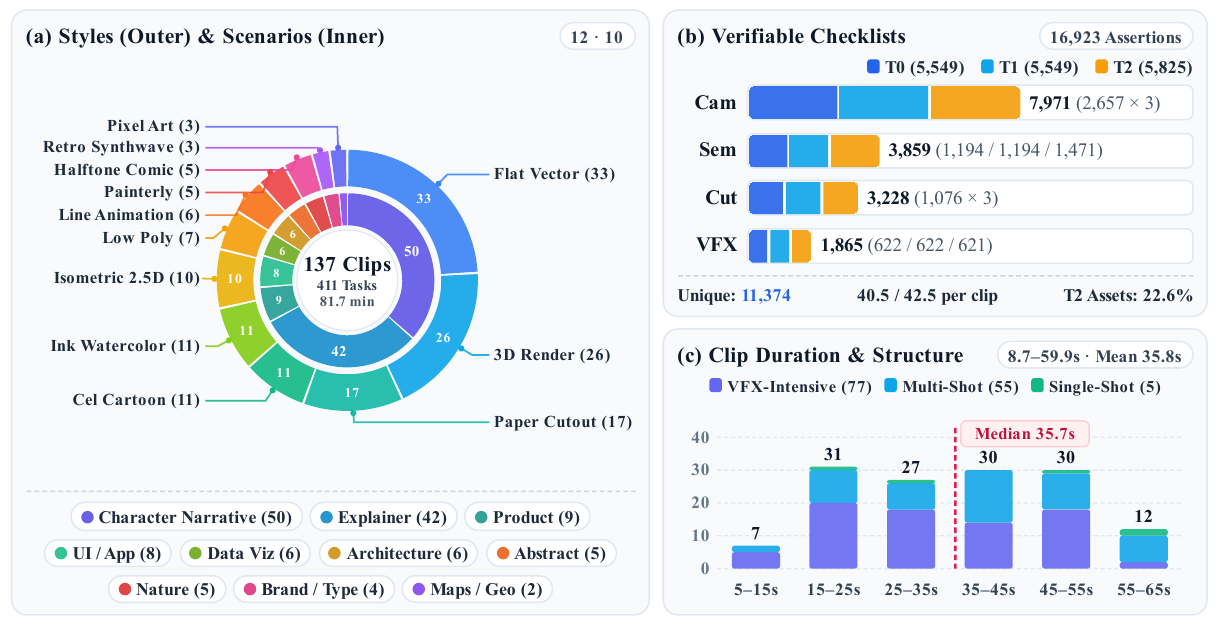}
  \caption{\textbf{Benchmark statistics and diversity.} (a)~Distribution of 137 clips across 12 styles and 10 scenarios (short scenario labels follow Appendix~\ref{app:taxonomy}). (b)~Breakdown of 16,923 verifiable assertions across tiers (T0/T1/T2). (c)~Clip duration and structural-type distribution.}
  \label{fig:stats}
\end{figure*}

\subsection{Evaluation Protocol}
\label{sec:eval}

\paragraph{Evaluation Dimensions.}
Evaluation spans two complementary blocks and six separately scored dimensions. The first block, \textit{Verifiable Checklists} ($\mathrm{Check}$), comprises 11,374 unique binary checks yielding 16,923 three-tier assertions, scored pass or fail across four dimensions. \textit{Cam} tests camera paths, framing, pacing, and intra-shot subject choreography. \textit{Cut} tests transition types and cross-cut matching. \textit{VFX} tests continuous effects such as particles, glow, smoke, physics collisions, and kinetic typography. \textit{Sem} tests core entities, palettes, and exact on-screen text ($S_1$), cross-shot consistency ($S_2$), and typography safe zones ($S_3$), while T2 also checks zero source-theme residuals and structured asset usage.

The second block, \textit{Perceptual and Engineering Quality} ($\mathrm{Qual}$), independently rates static craft and dynamic execution on five-level normalized scales from $0.00$ to $1.00$. \textit{Vis} evaluates geometric detail, surface texture, lighting and color fidelity, and compositional depth. \textit{Eng} targets polished slideshows that lack real motion, auditing five diagnostics: render artifacts, layout clipping, static slide-like motion, temporal flicker, and cut-boundary glitches. Full taxonomies, sandbox checks and judging schedules, and blind-judge verification appear in Appendices~\ref{app:taxonomy}, \ref{app:gates}, and~\ref{app:sanitization}, while five-level judge rubrics and complete cases appear in Appendix~\ref{app:example}.

\paragraph{Scoring Metric.}
Let $D$ denote the applicable checklist dimensions (Cam, Cut, VFX, Sem) for a clip, and $s_d \in [0,1]$ the pass rate on dimension $d$. We average $s_d$ into $\mathrm{Check}$, average Vis and Eng into $\mathrm{Qual}$, and compute (Equations~\ref{eq:pillars}--\ref{eq:overall}):
\begin{gather}
  \mathrm{Check} = \tfrac{1}{|D|}\!\sum_{d \in D} s_d, \quad \mathrm{Qual} = \tfrac{\mathrm{Vis} + \mathrm{Eng}}{2}, \label{eq:pillars} \\[-2pt]
  \mathrm{Overall} = \sqrt{\mathrm{Check} \times \mathrm{Qual}}. \label{eq:overall}
\end{gather}
All models run in an identical offline sandbox, and any missing delivery or automated-check failure scores $0.0$ (Appendix~\ref{app:gates}). Unlike linear sums, the geometric mean avoids arbitrary weights and makes both checklist adherence and visual and engineering quality necessary conditions: collapsing either block reduces the score to zero. To capture zero-defect difficulty without collapsing open-weight differentiation, we pair continuous scoring with a dimension-level strict score $\mathrm{Strict} = \sqrt{\mathrm{Check}_{0/1} \times \mathrm{Qual}}$, where $\mathrm{Check}_{0/1} = \frac{1}{|D|}\sum_{d \in D} \mathbb{I}[s_d = 1]$ credits a dimension only when all its checks pass. Tiers average all 137 clips, Macro averages all three tiers, and full-task pass rates appear in Appendix~\ref{app:ablations}.

\subsection{Benchmark Statistics}
\label{sec:stats}

Figure~\ref{fig:stats} summarizes \bench{}: 137 clips and 411 aligned tasks totaling 81.7 minutes (8.7--59.9\,s, median 35.7\,s) across 12 styles and 10 scenarios. Its 11,374 unique checks yield 16,923 three-tier assertions: T0 and T1 share 5,549 checks (40.5/clip), while T2 has 5,825 (42.5/clip), adding 277 adaptation items and omitting one source-only VFX item. Every T2 task provides two anchors, and 22.6\% include structured assets.

\begin{table*}[t]
  \centering
  \resizebox{\textwidth}{!}{%
  \footnotesize
  \setlength{\tabcolsep}{4.8pt}
  \begin{tabular}{@{}lccccccc|ccc|c@{}}
    \toprule
    \multirow{2}{*}{\textbf{Agent}} & \multirow{2}{*}{\textbf{Valid}} & \multicolumn{6}{c|}{\textbf{Six Dimensions (3-Tier Macro)}} & \multicolumn{3}{c|}{\textbf{By Tier}} & \multirow{2}{*}{\textbf{Overall}} \\
    & & Cam & Cut & VFX & Sem & Vis & Eng & T0 & T1 & T2 & \\
    \midrule
    \rowcolor{gray!12} \multicolumn{12}{@{}l}{\textit{Proprietary Frontier Agents}} \\
    GPT-6.2-Sol (Codex) & \textbf{410} & \textbf{84.7} & \textbf{94.4} & \textbf{76.9} & \textbf{91.9} & \textbf{73.7} & \textbf{84.0} & \textbf{87.0} & \textbf{83.0} & \textbf{79.4} & \textbf{83.1} \\
    Gemini 4 Neon (Antigravity) & \textbf{410} & 79.5 & 91.7 & 74.1 & 91.7 & 64.4 & 77.8 & 81.3 & 76.8 & 74.9 & 77.7 \\
    \midrule
    \rowcolor{gray!12} \multicolumn{12}{@{}l}{\textit{Open-Weight Frontier Agents}} \\
    Kimi-K3.1-Pro (Codex) & 399 & 45.3 & 62.6 & 31.9 & 62.3 & 48.5 & 46.6 & 64.6 & 37.9 & 44.2 & 48.9 \\
    DeepSeek-V4.1-Flash-1017 (Codex) & 362 & 39.3 & 60.5 & 29.4 & 53.5 & 40.3 & 40.9 & 56.3 & 30.1 & 42.3 & 42.9 \\
    Step-5-Preview (Codex) & 383 & 21.8 & 44.0 & 11.5 & 26.9 & 27.1 & 28.6 & 33.8 & 18.6 & 24.7 & 25.7 \\
    GLM-5.3-Flash (Codex) & 400 & 20.5 & 40.9 & 11.0 & 25.3 & 26.4 & 30.0 & 32.2 & 20.3 & 23.1 & 25.2 \\
    MiMo-V2.6-Pro (Codex) & 408 & 17.7 & 37.2 & 9.8 & 24.4 & 23.5 & 29.1 & 34.3 & 9.6 & 22.3 & 22.0 \\
    \bottomrule
  \end{tabular}}
  \caption{\textbf{Main results under continuous scoring (0--100 scale, 411 tasks).} Valid counts verified runs; applicable clips per tier: 137 (Cam/Sem), 130 (Cut), 87 (VFX); bold marks top column scores.}
  \label{tab:main_leaderboard}
\end{table*}

\begin{table*}[t]
  \centering
  \resizebox{\textwidth}{!}{%
  \footnotesize
  \setlength{\tabcolsep}{4.8pt}
  \begin{tabular}{@{}lccccccc|ccc|c@{}}
    \toprule
    \multirow{2}{*}{\textbf{Agent}} & \multirow{2}{*}{\textbf{Valid}} & \multicolumn{6}{c|}{\textbf{Six Dimensions (3-Tier Macro)}} & \multicolumn{3}{c|}{\textbf{By Tier}} & \multirow{2}{*}{\textbf{Strict}} \\
    & & Cam$_{0/1}$ & Cut$_{0/1}$ & VFX$_{0/1}$ & Sem$_{0/1}$ & Vis & Eng & T0 & T1 & T2 & \\
    \midrule
    \rowcolor{gray!12} \multicolumn{12}{@{}l}{\textit{Proprietary Frontier Agents}} \\
    GPT-6.2-Sol (Codex) & \textbf{410} & \textbf{31.1} & \textbf{76.4} & \textbf{37.9} & \textbf{59.6} & \textbf{73.7} & \textbf{84.0} & \textbf{77.3} & \textbf{53.3} & \textbf{46.6} & \textbf{59.1} \\
    Gemini 4 Neon (Antigravity) & \textbf{410} & 20.9 & 65.1 & 32.6 & 56.9 & 64.4 & 77.8 & 68.3 & 45.9 & 36.6 & 50.3 \\
    \midrule
    \rowcolor{gray!12} \multicolumn{12}{@{}l}{\textit{Open-Weight Frontier Agents}} \\
    Kimi-K3.1-Pro (Codex) & 399 & 3.4 & 29.2 & 8.0 & 14.6 & 48.5 & 46.6 & 35.4 & 6.8 & 7.1 & 16.4 \\
    DeepSeek-V4.1-Flash-1017 (Codex) & 362 & 1.0 & 28.2 & 4.2 & 8.0 & 40.3 & 40.9 & 25.5 & 7.8 & 4.8 & 12.7 \\
    Step-5-Preview (Codex) & 383 & 0.0 & 15.6 & 1.5 & 0.0 & 27.1 & 28.6 & 9.3 & 1.7 & 2.5 & 4.5 \\
    GLM-5.3-Flash (Codex) & 400 & 0.0 & 10.5 & 2.3 & 0.5 & 26.4 & 30.0 & 6.4 & 1.3 & 2.5 & 3.4 \\
    MiMo-V2.6-Pro (Codex) & 408 & 0.2 & 14.1 & 0.4 & 0.2 & 23.5 & 29.1 & 9.1 & 1.4 & 1.6 & 4.0 \\
    \bottomrule
  \end{tabular}}
  \caption{\textbf{Main results under dimension-level strict scoring (0--100 scale, 411 tasks).} Valid counts verified runs; each checklist dimension earns credit only when every item passes; bold marks top column scores.}
  \label{tab:strict_leaderboard}
\end{table*}

\section{Evaluation on \bench{}}
\label{sec:exp}

\subsection{Setup}
\label{sec:setup}

We evaluate seven frontier coding agents across all 411 tasks in an identical 6-hour offline CPU sandbox: proprietary GPT-6.2-Sol and Gemini~4~Neon, plus open-weight Kimi-K3.1-Pro, DeepSeek-V4.1-Flash-1017, Step-5-Preview, GLM-5.3-Flash, and MiMo-V2.6-Pro. Because Gemini~4~Neon runs in Antigravity while the others run in Codex, all comparisons characterize end-to-end agent systems under matched budgets (Appendix~\ref{app:gates}). Scores span 0--100 with missing deliveries and automated-check failures set to $0.0$, judged uniformly by Gemini~4~Neon (Neon-J). We report continuous scores in Table~\ref{tab:main_leaderboard} and dimension-level strict scores in Table~\ref{tab:strict_leaderboard}. Re-evaluating all 2,772 verified videos with Kimi-K3.1-Pro (Kimi-J) preserves identical rankings, confirming cross-judge stability. Our 40-clip human blind audit confirms close alignment with Neon-J at 95.9\% checklist agreement and no overall lenient bias (Appendix~\ref{app:reliability}).

\subsection{Main Results}
\label{sec:main_results}

\begin{figure*}[t]
  \centering
  \includegraphics[width=1\textwidth]{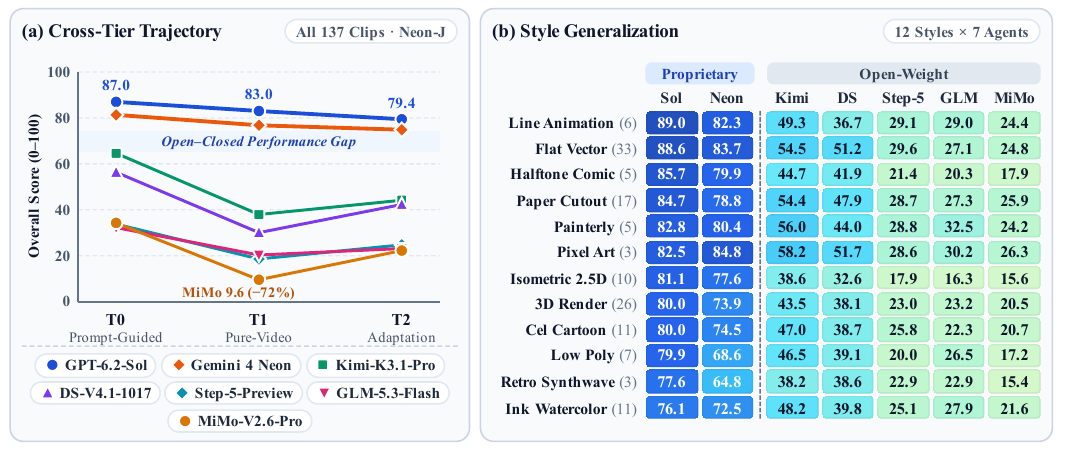}
  \caption{\textbf{Cross-tier trajectories and style generalization.} (a)~Continuous tier scores across seven agents. (b)~Macro scores by visual style (short names follow Table~\ref{tab:main_leaderboard}; DS = DeepSeek-V4.1-Flash-1017).}
  \label{fig:diagnostics}
\end{figure*}

\paragraph{Open--Closed Capability Gap.}
Tables~\ref{tab:main_leaderboard} and~\ref{tab:strict_leaderboard} and Figure~\ref{fig:headline}(b) reveal a steep gap between proprietary and open-weight agents. Under continuous scoring, proprietary leaders outscore the best open-weight model by roughly 30 points. Under dimension-level strict scoring, where a dimension earns credit only when every check passes, this ratio widens from $1.6\times$--$3.8\times$ to $3\times$--$17\times$, pushing open-weight scores down to 3.4--16.4; full-task pass rates appear in Appendix~\ref{app:ablations}. Strict evaluation also exposes fragility hidden by continuous averages: moving to pure-video T1 cuts even GPT-6.2-Sol by 24.0 points, and open-weight zero-defect camera rates nearly vanish. Because multi-shot clips pack dozens of coupled constraints, local slips accumulate under strict scoring, widening the proprietary-to-open strict ratio from $6.3\times$ to $7.6\times$ across complexity bands (Appendix~\ref{app:ablations}).

\begin{figure*}[t]
  \centering
  \includegraphics[width=1\textwidth]{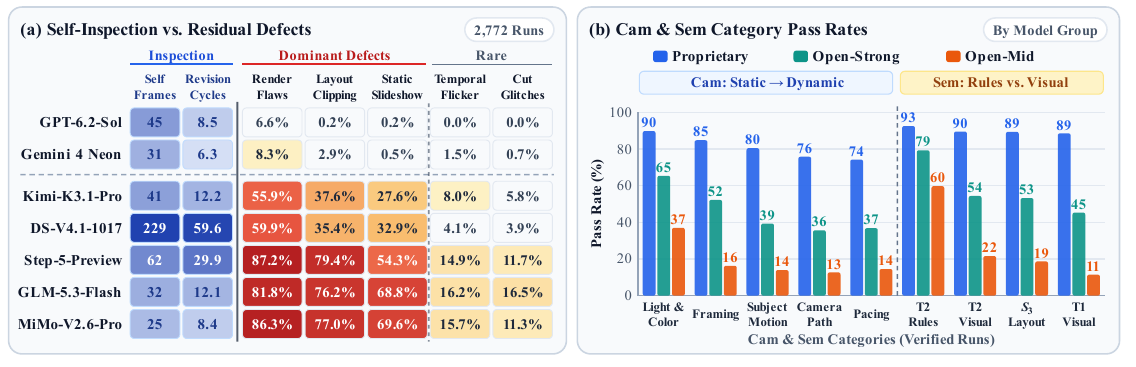}
  \caption{\textbf{Anatomy of the open--closed gap.} (a)~Mean self-inspections and revision cycles vs.\ major or widespread residual defects over 2,772 verified runs (Appendix~\ref{app:ablations}, Table~\ref{tab:app_traj}). (b)~Cam and Sem pass rates on verified runs (Open-Strong: Kimi, DS; Open-Mid: Step-5, GLM, MiMo), contrasting T2 Rules with visual grounding and layout.}
  \label{fig:gap_anatomy}
\end{figure*}

\paragraph{Prompt Guidance vs.~Pure Video.}
Open-weight agents rely heavily on textual guidance, collapsing without \textit{prompt.txt} and rebounding on T2 mainly on semantic dimensions where replacement inputs restore partial guidance. In Figure~\ref{fig:diagnostics}(a) and Tables~\ref{tab:main_leaderboard} and~\ref{tab:t12_breakdown}, proprietary models decline smoothly, losing about 4 points without \textit{prompt.txt} due to strong native video parsing. All five open-weight models drop sharply on T1 yet rebound by 2.8 to 12.7 points on T2. Entity mappings, anchors, and assets lower planning ambiguity: on jointly verified clips (Table~\ref{tab:t12_breakdown}), open-weight Sem climbs 9 to 24 points, combining 4.1 to 16.1 points on shared visual semantics with strong T2 rule compliance in Figure~\ref{fig:gap_anatomy}(b). Across total T1-to-T2 gains, four open-weight agents improve by 3.2 to 12.7 points on jointly verified clips, whereas DeepSeek-V4.1-Flash-1017 drops on its 90 paired clips (Table~\ref{tab:t12_breakdown}) and rebounds via a net gain of 45 verified deliveries (Appendix~\ref{app:ablations}, Table~\ref{tab:app_paired}). Without a motion script, however, open-weight Cam and Cut stall near T1 lows, with Kimi-K3.1-Pro and DeepSeek-V4.1-Flash-1017 dropping on both. Conversely, proprietary models already near 90 on T1 semantics, leaving little headroom while adaptation lowers camera and overall scores.

\begin{table}[t]
  \centering
  \resizebox{\columnwidth}{!}{%
  \footnotesize
  \renewcommand{\arraystretch}{1.20}
  \setlength{\tabcolsep}{1.6pt}
  \begin{tabular}{@{}lccccc@{}}
    \toprule
    \textbf{Agent} & $\mathbf{n}$ & \textbf{Cam} & \textbf{Cut} & \textbf{Sem} & \textbf{Ov.} \\
    \midrule
    \rowcolor{gray!12} \multicolumn{6}{@{}l}{\textit{Proprietary Agents (T1 / T2)}} \\
    GPT-6.2-Sol & 137 & 83.5/74.2 & 93.7/91.4 & 88.3/90.1 & 83.0/79.4 \\
    Gemini 4 Neon & 136 & 78.3/66.9 & 90.1/86.9 & 88.6/90.2 & 77.3/74.8 \\
    \midrule
    \rowcolor{gray!12} \multicolumn{6}{@{}l}{\textit{Open-Weight Agents (T1 / T2)}} \\
    Kimi-K3.1-Pro & 127 & 31.9/30.6 & 53.9/51.1 & 44.9/62.1 & 40.9/44.6 \\
    \makecell[l]{DeepSeek-V4.1-\\Flash-1017} & 90 & 38.4/30.9 & 66.4/52.5 & 46.4/55.1 & 45.4/43.0 \\
    Step-5-Preview & 121 & 13.1/17.0 & 34.6/35.0 & 13.5/31.3 & 20.3/26.0 \\
    GLM-5.3-Flash & 131 & 14.1/14.7 & 33.2/32.5 & 16.2/26.9 & 20.8/24.0 \\
    MiMo-V2.6-Pro & 135 & 7.4/11.9 & 22.9/23.1 & 4.8/28.7 & 9.7/22.4 \\
    \bottomrule
  \end{tabular}}
  \caption{\textbf{Paired T1 / T2 continuous scores (0--100).} Covers $n$ clips jointly verified on both T1 and T2; Ov.\ = Overall.}
  \label{tab:t12_breakdown}
\end{table}

\paragraph{Reliability vs.~Craft.}
Table~\ref{tab:main_leaderboard} also separates completion reliability from visual craft. MiMo-V2.6-Pro achieves a 99.3\% completion rate nearly matching proprietary leaders, yet finishes last overall. Conversely, DeepSeek-V4.1-Flash-1017 delivers the fewest clips due to 46 timeouts concentrated on pure-video T1 (Appendix~\ref{app:ablations}, Table~\ref{tab:app_paired}; Appendix~\ref{app:gates}, Table~\ref{tab:app_gates}), yet still ranks second among open-weight systems despite scoring every timeout as zero. Under a fixed 6-hour budget, conservative agents secure completion with minimal 2D templates, whereas ambitious blind parsing risks timeouts. Tracking both delivery and quality separates runtime failures from weak craft.

\section{Dissecting the Open--Closed Gap}
\label{sec:analysis}

\subsection{Ineffective Visual Self-Critique}
\label{sec:failure_anatomy}

Open-weight execution failures reflect not a lack of visual inspection, but an ineffective inspect-and-revise loop. Figure~\ref{fig:gap_anatomy}(a) and Appendix~\ref{app:ablations} (Table~\ref{tab:app_traj}) pair all 2,772 verified runs with their trajectories and five engineering defects. Every agent inspects rendered frames and edits code on 99.5\%--100\% of runs, with open-weight agents running $1\times$--$9\times$ as many cycles as proprietary leaders (8.4--59.6 vs.\ 6.3--8.5). Yet heavy review rarely clears major defects: proprietary leaders keep clipping and widespread static motion below 3\%, while open-weight runs still carry 28\%--87\% render flaws, clipping, and static slideshows, with flicker and cut glitches rare. Whether flaws persist from missed timestamps, misdiagnosed frames, or failed edits, two patterns emerge: stopping early with visible flaws, and cycling through dozens of revisions without clearing dominant defects.

\subsection{Fine-Grained Skill Asymmetry}
\label{sec:skill_asymmetry}

Open-weight agents pair moderate static framing and explicit rule compliance with severe deficits in continuous motion and visual grounding in Figure~\ref{fig:gap_anatomy}(b) (taxonomy in Appendix~\ref{app:taxonomy}). First, within Cam, they exhibit a sharp static-to-dynamic split: moderate lighting and framing pass rates collapse on continuous motion, with both open-weight groups trailing proprietary leaders by at least 40 percentage points on camera paths and subject motion and 37 points on pacing. Static parameters suffice for color and framing, whereas smooth motion demands coupled cross-frame trajectories. Second, within Sem, open-weight agents obey explicit rules well yet falter on visual grounding. On explicit T2 replacement and zero-residual rules (T2 Rules), the Open-Strong and Open-Mid groups in Figure~\ref{fig:gap_anatomy}(b) average 79\% and 60\%, but pass rates drop sharply on T2 visual semantics (T2 Visual) and further on pure-video semantics (T1 Visual) and safe-zone layout ($S_3$ Layout), echoing Figure~\ref{fig:gap_anatomy}(a)'s clipping spikes.

\begin{figure}[t]
  \centering
  \includegraphics[width=1\columnwidth]{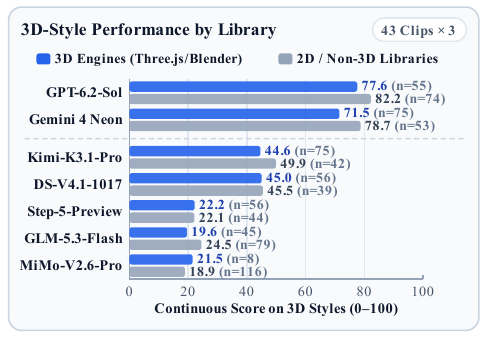}
  \caption{\textbf{3D-style scores by rendering library.} Across 43 3D, isometric, and low-poly clips (129 tasks/agent), $n$ counts verified runs using 3D engines (Three.js/Blender) vs.\ 2D/non-3D libraries (Canvas, SVG, Pillow, Cairo); rest failed or unclassified.}
  \label{fig:tool_myth}
\end{figure}

\subsection{Visual Styles and Library Choices}
\label{sec:tool_myth}

The open--closed gap on 3D and isometric styles stems less from choosing a 3D engine than from spatial craft inside it. In Figure~\ref{fig:diagnostics}(b), agents score highest on crisp 2D styles like flat vector and pixel art, whereas isometric 2.5D yields the widest 55.1-point gap and lowest 24.2 open-weight mean, with 3D render, low poly, retro synthwave, and halftone comic also falling below 30. Across all 43 clips in the three 3D styles (129 tasks per agent; Figure~\ref{fig:tool_myth}), four of five open-weight agents invoke Three.js or Blender across 45 to 75 verified runs, with only MiMo-V2.6-Pro rarely doing so ($n = 8$). Although library choice is observational and proprietary models also dip on 3D subsets, open-weight agents still trail GPT-6.2-Sol by 33 to 58 points inside identical 3D engines, highlighting craft.

\subsection{Takeaways for Open-Weight Agents}
\label{sec:takeaways}

Our observational diagnostics point to three testable post-training directions beyond scaling code or loops. First, \textit{strengthen visual self-critique and pixel-to-code repair}: because open-weight agents already inspect frames, training should target reliable defect localization and precise edits to improve revision convergence. Second, \textit{strengthen unguided video-to-motion grounding}: supervise raw video-to-motion code directly or pair visual parsing with structured shot-planning scripts to narrow the Cam split. Third, \textit{prioritize procedural craft over library choice}: strengthen 3D geometry, shading, and VFX shaders rather than merely prompting 3D imports.

\section{Conclusion}
\label{sec:conclusion}

We introduced \bench{}, built from 137 clips, 411 aligned tasks, and 16,923 verifiable checks for programmatic video recreation and adaptation. Across seven frontier agents, even the strongest reaches only 59.1 under dimension-level strict scoring, backed by identical cross-judge rankings and 95.9\% human agreement. Trajectory and checklist audits show that open-weight agents inspect frames and pick suitable libraries; the gap stems from weak visual self-repair, poor unguided alignment and motion, and limited craft, suggesting clear post-training directions.

\beforelimitations
\section*{Limitations}

\bench{} focuses on visual cinematography, semantic adherence, and dynamic engineering quality, leaving two boundaries for future work.
\textit{(1)~No Audio Track.} All reference clips and candidate videos are silent streams; audiovisual beat synchronization and voiceover alignment remain out of scope.
\textit{(2)~Offline CPU Sandbox.} To guarantee deterministic reproducibility across environments, agents run on standardized offline CPU nodes without GPU ray tracing. This budget constrains complex 3D shader and photorealistic rendering choices within the 6-hour limit and shapes the observational library trade-offs analyzed in \S\ref{sec:tool_myth}.

\section*{Ethics Statement}

\textit{(1)~Source Clips, Privacy, and Licensing.} All 137 reference clips are animated or motion-graphics works; live-action human footage was excluded, and no real human faces or private scenes appear. Checklists, prompts, visual anchors, evaluation code, and reference clips with full source attribution metadata are released strictly for non-commercial academic research, respecting original copyrights and honoring takedown requests.
\textit{(2)~Human Review.} Borderline checks, Stage~II adjudications, and the 40-clip blind audit were conducted voluntarily by internal research team members on benign animated content with anonymized agent identities.
\textit{(3)~Safety and Intended Use.} \bench{} targets benign programmatic graphics such as educational explainers, data visualization, and interface demos rather than photorealistic synthesis or deepfakes, and executes all agents inside isolated offline CPU sandboxes without internet access.

\bibliography{custom}

\clearpage
\appendix
\raggedbottom

\section{Taxonomy, Complexity, and Quality Rubrics}
\label{app:taxonomy}

\paragraph{Four-Dimension Structural and Semantic Taxonomy.}
Table~\ref{tab:app_taxonomy} summarizes the controlled vocabularies governing checklist authoring across Cam, Cut, VFX, and Sem. All 137 clips span 12 visual styles: Flat Vector, 3D Render, Paper Cutout, Cel Cartoon, Ink Watercolor, Isometric 2.5D, Low Poly, Line Animation, Painterly, Halftone Comic, Retro Synthwave, and Pixel Art. They also cover 10 scenarios: Character Narrative, Principle Explanation, Product Showcase, Data Visualization, UI / App Demo, Brand / Kinetic Typography, Architecture / Interior, Nature / Ecology, Maps / Geography, and Abstract / Music Visualization.

\begin{table}[ht]
  \centering
  \footnotesize
  \setlength{\tabcolsep}{3.5pt}
  \begin{tabular}{@{}l>{\raggedright\arraybackslash}p{5.85cm}@{}}
    \toprule
    \textbf{Dimension} & \textbf{Controlled Vocabulary Coverage} \\
    \midrule
    Cam & 6 families, 39 subtypes: Framing (7), Camera Motion (11: dolly, pan, tilt, truck, crane, orbit, track, etc.), Motion Quality (4: easing, bounce, holds), Timing (6), Lighting and Color Dynamics (4), and In-Frame Subject and Text Dynamics (7). \\
    Cut & 12 transitions (hard cut, dissolve, fade-black/white, wipe, push, zoom-through, whip-pan, occlusion mask, morph, etc.) plus 3 cross-cut match relations (action, graphic, gaze/focus). \\
    VFX & 13 dynamic effects: particles, glow/bloom, optical flare/refraction, smoke/fluid, path stroke, kinetic text effects, counter/chart growth, glitch or cathode-ray tube scanlines, depth-of-field, physics collision, trails, weather, and energy. \\
    Sem & 3 complementary groups: $S_1$ core entities, props, palettes, and exact text (plus T2 zero residuals), $S_2$ cross-shot identity and state consistency, and $S_3$ typography legibility or text-free safe zones. \\
    \bottomrule
  \end{tabular}
  \caption{\textbf{Controlled taxonomy for checklist authoring and automated schema validation.}}
  \label{tab:app_taxonomy}
\end{table}

\paragraph{Five-Level Quality Grading Rubrics (Vis and Eng).}
Table~\ref{tab:app_quality_rubric} summarizes the five normalized rating levels ($\{0.00, 0.25, 0.50, 0.75, 1.00\}$) used for Vis and Eng. Full judge prompt criteria and diagnostic rules appear in Appendix~\ref{app:example} (Table~\ref{tab:app_quality_prompts}).

\begin{table}[ht]
  \centering
  \footnotesize
  \renewcommand{\arraystretch}{0.94}
  \setlength{\tabcolsep}{3.0pt}
  \begin{tabular}{@{}c>{\raggedright\arraybackslash}p{3.15cm}>{\raggedright\arraybackslash}p{3.15cm}@{}}
    \toprule
    \textbf{Score} & \textbf{Vis} & \textbf{Eng} \\
    \midrule
    \textbf{1.00} & Production-grade geometry, lighting, surface texture, and spatial depth matching reference craft. & Clean continuous motion across all shots; zero render artifacts, clipping, flicker, or cut-boundary glitches. \\
    \textbf{0.75} & Polished composition and palette with minor simplification in fine micro-detail or shading. & Smooth execution overall with at most one to two localized minor blemishes. \\
    \textbf{0.50} & Recognizable structure and style, but noticeably flatter shading, simpler primitives, or uneven polish. & One major defect, static slide-like motion across half the clip, or three or more minor local flaws. \\
    \textbf{0.25} & Crude placeholder shapes, jarring palette mismatch, or sparse unstyled wireframe layouts. & Widespread defects: full-video static slideshow motion or two or more major flaws. \\
    \textbf{0.00} & Broken, blank, corrupted, or visually illegible rendering. & Unwatchable playback: prolonged freezes, black screens, or catastrophic render failure. \\
    \bottomrule
  \end{tabular}
  \caption{\textbf{Five-level normalized rating rubrics for Vis and Eng.}}
  \label{tab:app_quality_rubric}
\end{table}

\paragraph{Objective Structural Complexity Score.}
We assign each clip a deterministic structural complexity score $c \in [0, 100]$, rounded to the nearest integer, from five objective features without using model outputs or style priors (Equation~\ref{eq:complexity}):
{\small
\begin{equation}
\begin{aligned}
  c &= \min\bigl(100,\; b_{\text{struct}} + \min(22, 1.7 N_{\text{shot}}) \\
    &\quad + \min(18, 0.52 |\text{Cam}|) + \min(12, 0.95 |\text{VFX}|) \\
    &\quad + \min(8, T / 7.5)\bigr),
\end{aligned}
\label{eq:complexity}
\end{equation}}%
where $b_{\text{struct}} \in \{14, 28, 40\}$ for single-shot, multi-shot sequence, and VFX-intensive clips, $N_{\text{shot}}$ is the effective shot count, $|\text{Cam}|$ and $|\text{VFX}|$ are checklist counts, and $T$ is duration in seconds. Across all 137 clips, scores span 32 to 93 with a median of 69.0 and mean of 68.9. We partition the benchmark into three balanced complexity bands: Low ($c < 65$; 46 clips, 33.6\%), Medium ($65 \le c < 80$; 62 clips, 45.3\%), and High ($c \ge 80$; 29 clips, 21.2\%). Mean shot count rises from 8.0 to 9.8 and 12.2, mean checklist density grows from 31.3 to 41.3 and 53.4 items, and VFX incidence climbs from 26.1\% to 74.2\% and 100.0\%, placing 66.4\% of the benchmark in the Medium and High bands.

\paragraph{Language Input Corpus Statistics.}
Table~\ref{tab:app_corpus} reports textual specification length across all 137 clips. Because T0 \textit{prompt.txt} is synchronized with the checklist, it serves as a fully specified textual upper bound rather than a brief user prompt, whereas T2 \textit{remix\_spec.json} provides theme-substitution rules without motion scripts.

\begin{center}
  \vspace{-2pt}
  \settabcap
  \scriptsize
  \setlength{\tabcolsep}{4.0pt}
  \begin{tabular}{@{}lcccc@{}}
    \toprule
    \textbf{Textual Artifact} & \textbf{Min} & \textbf{Med.} & \textbf{Mean} & \textbf{Max} \\
    \midrule
    T0 \textit{prompt.txt} (words) & 793 & 2,121 & 2,410 & 4,562 \\
    T0 time anchors / clip & 0 & 16 & 25.5 & 101 \\
    T2 \textit{remix\_spec.json} (words) & 989 & 1,705 & 1,777 & 3,277 \\
    Checklist item (words) & 8 & 44 & 48.1 & 329 \\
    \bottomrule
  \end{tabular}
  \caption{\textbf{Language input and checklist corpus statistics across all 137 clips.}}
  \label{tab:app_corpus}
\end{center}

\clearpage

\section{Judge Reliability and Human Alignment}
\label{app:reliability}

\begin{figure*}[t]
  \centering
  \includegraphics[width=1\textwidth]{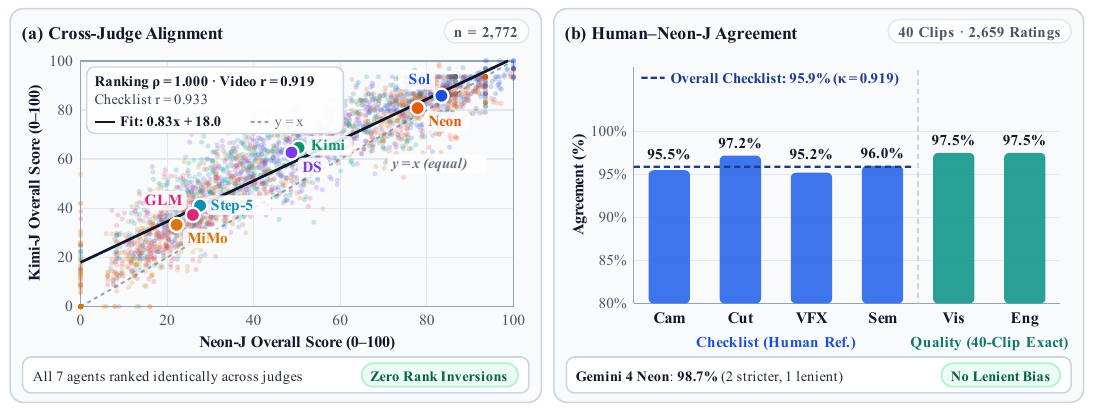}
  \caption{\textbf{Cross-judge consistency and human alignment.} (a)~Alignment between Neon-J and Kimi-J across all 2,772 verified videos (short names follow Figure~\ref{fig:diagnostics}). (b)~Human vs.\ Neon-J agreement across six dimensions.}
  \label{fig:reliability}
\end{figure*}

\paragraph{Cross-Judge Consistency.}
To verify judge independence, we re-evaluate all 2,772 verified videos with Kimi-J against Neon-J across three granularities in Table~\ref{tab:reliability} and Figure~\ref{fig:reliability}(a). Both judges yield an identical ranking of all seven agents at Spearman $\rho = 1.000$ with zero rank inversions, and a 21-cell tier-by-agent Pearson correlation of $r = 0.987$. Video-level overall scores correlate strongly at $r = 0.919$. On the four checklist dimensions, scores align at $r = 0.933$ with a Kimi-J minus Neon-J bias of $+0.068$ on the 0--1 scale. Across the two quality audits, Vis aligns closely at $r = 0.861$ and bias $+0.038$. Open-ended Eng shows lower inter-judge correlation ($r = 0.485$, bias $+0.242$) because Kimi-J grades engineering defects more leniently, likely reflecting weaker fine-grained visual defect discrimination, whereas Neon-J reaches 97.5\% exact clip-level human agreement on Eng below. Consequently, Kimi-J preserves exact agent rankings and closely matches the GPT-6.2-Sol lead over Gemini~4~Neon: $+5.0$ continuous and $+11.2$ strict under Kimi-J, compared with $+5.5$ and $+8.8$ under Neon-J. Its higher Eng scores narrow the open--closed continuous gap from 28.8--34.2 to 17.8--22.8 points and the strict ratio from $3.1\times$--$17.4\times$ to $2.2\times$--$12.0\times$.

\begin{table}[ht]
  \centering
  \resizebox{\columnwidth}{!}{%
  \footnotesize
  \setlength{\tabcolsep}{2.4pt}
  \begin{tabular}{@{}llll@{}}
    \toprule
    \textbf{Granularity} & \textbf{Pair} & \textbf{Metric (Scope)} & \textbf{Result} \\
    \midrule
    \textbf{Rank} & Neon-J vs.\ Kimi-J & Spearman $\rho$ (7 agents) & 1.000 \\
    \midrule
    \multirow{2}{*}{\textbf{Video}} & Neon-J vs.\ Kimi-J & Overall $r$ (2,772) & 0.919 \\
     & Human vs.\ Neon-J & 40-Clip Exact (Vis / Eng) & 97.5\% / 97.5\% \\
    \midrule
    \multirow{3}{*}{\textbf{Check}} & Neon-J vs.\ Kimi-J & Check $r$ (bias $+0.068$) & 0.933 \\
     & Human vs.\ Neon-J & Items (1,675; $\kappa = 0.919$) & 95.9\% \\
     & Human vs.\ Neon-J & Own clips (231) & 98.7\% \\
    \bottomrule
  \end{tabular}}
  \caption{\textbf{Cross-judge and human alignment across three granularities.} Rankings match across all 2,772 verified videos with no lenient bias; bias denotes Kimi-J minus Neon-J on the 0--1 scale, and ``Own clips'' denotes Gemini~4~Neon outputs.}
  \label{tab:reliability}
\end{table}

\paragraph{Human Alignment and Self-Preference Audit.}
Five independent annotators blind-reviewed 40 stratified clips across all seven models and three tiers, covering 6 five-rater overlap clips and 34 single-rater clips for 2,659 total ratings with zero ties. On the 6 overlap clips, inter-rater reliability reaches 91.9\% pairwise agreement, Fleiss' $\kappa = 0.835$, and Krippendorff's $\alpha = 0.836$. Across all 1,675 checklist items in Table~\ref{tab:reliability} and Figure~\ref{fig:reliability}(b), Human--Neon-J agreement reaches 95.9\% with Cohen's $\kappa = 0.919$, spanning 95.5\% on Cam, 97.2\% on Cut, 95.2\% on VFX, and 96.0\% on Sem. Clip-level median quality ratings achieve 97.5\% exact agreement on both Vis and Eng, with 100\% within one rating level and 96.9\% and 98.4\% raw agreement across all 64 ratings. Across agents in Table~\ref{tab:app_judge_human}, Neon-J leans stricter rather than lenient overall, with 47 stricter versus 21 lenient verdicts, and shows no self-preference between frontier leaders: agreement reaches 98.7\% on Gemini~4~Neon and 98.0\% on GPT-6.2-Sol, with a stricter-rate Fisher's exact $p = 1.000$. Recomputing whole-video scores from human verdicts closely tracks Neon-J at $r = 0.994$ for Continuous, $r = 0.940$ for Strict, and 98.6\% for dimension all-pass agreement.

\begin{table*}[t]
  \centering
  \resizebox{\textwidth}{!}{%
  \scriptsize
  \setlength{\tabcolsep}{4.0pt}
  \begin{tabular}{@{}lc|cc|cc|ccc@{}}
    \toprule
    \multirow{2}{*}{\textbf{Agent}} & \multirow{2}{*}{\textbf{Valid}} & \multicolumn{2}{c|}{\textbf{Neon-J (All 411 Tasks)}} & \multicolumn{2}{c|}{\textbf{Kimi-J (All 411 Tasks)}} & \multicolumn{3}{c}{\textbf{40-Clip Human Blind Audit (Ref.)}} \\
    & & Continuous & Strict & Continuous & Strict & Agree (Items) & Neon-J Lenient & Neon-J Stricter \\
    \midrule
    GPT-6.2-Sol (Codex) & \textbf{410} & \textbf{83.1} & \textbf{59.1} & \textbf{85.6} & \textbf{62.1} & 98.0\% (192/196) & 2 & 2 \\
    Gemini 4 Neon (Antigravity) & \textbf{410} & 77.7 & 50.3 & 80.6 & 50.9 & 98.7\% (228/231) & 1 & 2 \\
    Kimi-K3.1-Pro (Codex) & 399 & 48.9 & 16.4 & 62.7 & 23.3 & 96.1\% (268/279) & 6 & 5 \\
    DeepSeek-V4.1-Flash-1017 (Codex) & 362 & 42.9 & 12.7 & 55.2 & 18.9 & 96.9\% (279/288) & 5 & 4 \\
    Step-5-Preview (Codex) & 383 & 25.7 & 4.5 & 38.3 & 6.8 & 96.1\% (197/205) & 1 & 7 \\
    GLM-5.3-Flash (Codex) & 400 & 25.2 & 3.4 & 36.3 & 5.2 & 95.3\% (225/236) & 3 & 8 \\
    MiMo-V2.6-Pro (Codex) & 408 & 22.0 & 4.0 & 33.0 & 5.8 & 90.8\% (218/240) & 3 & 19 \\
    \midrule
    \textbf{Total / Alignment} & \textbf{2,772} & \multicolumn{4}{c|}{\textbf{Rank $\rho = 1.000$ \quad Video $r = 0.919$ \quad Check $r = 0.933$}} & \textbf{95.9\% (1,607/1,675)} & \textbf{21} & \textbf{47} \\
    \bottomrule
  \end{tabular}}
  \caption{\textbf{Full cross-judge comparison across 2,772 verified videos and 40-clip human blind audit breakdown.} Kimi-J preserves the exact seven-agent ranking. Ref.\ uses five-rater majority votes on 6 overlap clips and single-rater verdicts on 34 clips, confirming Neon-J leans stricter rather than lenient across agents.}
  \label{tab:app_judge_human}
\end{table*}

\FloatBarrier

\section{Extended Results, Calibration, and Complexity Scaling}
\label{app:ablations}

\begin{figure*}[t]
  \centering
  \includegraphics[width=1\textwidth]{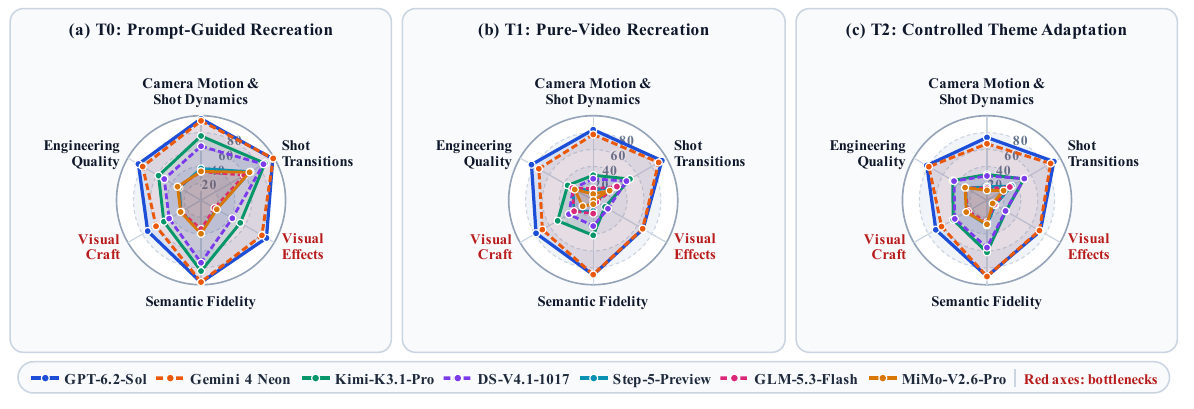}
  \caption{\textbf{Per-tier six-dimension capability profiles across T0, T1, and T2.} Red axes highlight VFX, the hardest checklist dimension for every agent, and Vis, a persistent bottleneck for proprietary leaders and guided T0. Open-weight contours collapse sharply on pure-video T1, pushing Cam below Vis, while T2 recovers mainly on Sem and Eng as Cam and Cut stall.}
  \label{fig:radar}
\end{figure*}

\paragraph{Per-Tier Capability Profiles and Paired Delivery Diagnosis.}
Figure~\ref{fig:radar} and Table~\ref{tab:app_dims} expand our main results across all three tiers and six dimensions on the full 137-clip benchmark, scoring missing or rejected runs as $0.0$. Across all tiers, 137 clips include Cam and Sem checks, 130 include Cut, and 87 include VFX, with 84 clips covering all four dimensions. On that common 84-clip subset, VFX still scores lowest among checklist dimensions under continuous macro scoring for every agent, ranging from 73.5 to 76.9 versus 76.8 to 82.6 on Cam for proprietary leaders, and 10.0 to 32.4 versus 16.6 to 43.4 on Cam for open-weight agents. To separate delivery timeouts from delivered execution quality without introducing cross-model selection bias, Table~\ref{tab:app_paired} reports per-tier verified delivery counts alongside each agent's own three-tier paired subset covering clips verified on T0, T1, and T2. Across all five open-weight agents, removing \textit{prompt.txt} on T1 sharply degrades every checklist dimension even on verified runs. On T2, entity mappings, visual anchors, and structured assets act as partial guidance that lifts Sem and restores delivery completion, while Cam and Cut remain near T1 lows. Decomposing the full 137-clip T1-to-T2 gain separates same-clip quality shifts from delivery recovery. Step-5-Preview, GLM-5.3-Flash, and MiMo-V2.6-Pro improve primarily on jointly verified clips, adding $+5.1$, $+3.0$, and $+12.5$ points, while Kimi-K3.1-Pro combines same-clip gains of $+3.4$ with $+2.8$ from delivery recovery. By contrast, DeepSeek-V4.1-Flash-1017 rebounds solely via delivery recovery at $+13.8$ points, offsetting a $-1.6$-point weighted drop on its 90 jointly verified clips.

\begin{table*}[t]
  \centering
  \resizebox{\textwidth}{!}{%
  \scriptsize
  \setlength{\tabcolsep}{3.4pt}
  \begin{tabular}{@{}lcccccc|cccccc|cccccc@{}}
    \toprule
    \multirow{2}{*}{\textbf{Agent}} & \multicolumn{6}{c|}{\textbf{T0 (All 137 Clips)}} & \multicolumn{6}{c|}{\textbf{T1 (All 137 Clips)}} & \multicolumn{6}{c}{\textbf{T2 (All 137 Clips)}} \\
    & Cam & Cut & VFX & Sem & Vis & Eng & Cam & Cut & VFX & Sem & Vis & Eng & Cam & Cut & VFX & Sem & Vis & Eng \\
    \midrule
    \rowcolor{gray!12} \multicolumn{19}{@{}l}{\textit{Proprietary Frontier Agents}} \\
    GPT-6.2-Sol (Codex) & \textbf{96.4} & 98.1 & \textbf{89.4} & \textbf{97.2} & \textbf{73.0} & \textbf{85.6} & \textbf{83.5} & \textbf{93.7} & \textbf{68.2} & \textbf{88.3} & \textbf{78.2} & \textbf{84.3} & \textbf{74.2} & \textbf{91.4} & \textbf{73.0} & 90.1 & \textbf{70.0} & \textbf{82.1} \\
    Gemini 4 Neon (Antigravity) & 93.9 & \textbf{98.7} & 83.2 & 96.8 & 61.4 & 79.7 & 77.7 & 89.4 & 67.5 & 88.0 & 69.5 & 74.3 & 66.8 & 87.0 & 71.7 & \textbf{90.2} & 62.1 & 79.4 \\
    \midrule
    \rowcolor{gray!12} \multicolumn{19}{@{}l}{\textit{Open-Weight Frontier Agents}} \\
    Kimi-K3.1-Pro (Codex) & 75.9 & 87.3 & 53.7 & 83.9 & 50.7 & 58.0 & 29.6 & 50.2 & 16.1 & 41.6 & 48.6 & 35.0 & 30.4 & 50.4 & 25.9 & 61.5 & 46.3 & 46.7 \\
    DeepSeek-V4.1-Flash-1017 (Codex) & 63.8 & 85.2 & 42.7 & 73.8 & 43.6 & 50.2 & 25.4 & 45.4 & 20.1 & 30.6 & 33.1 & 27.6 & 28.6 & 51.0 & 25.3 & 56.1 & 44.1 & 45.1 \\
    Step-5-Preview (Codex) & 37.6 & 67.5 & 21.1 & 38.6 & 27.0 & 29.6 & 11.9 & 30.8 & 2.1 & 12.7 & 26.6 & 27.4 & 15.9 & 33.8 & 11.3 & 29.5 & 27.8 & 28.8 \\
    GLM-5.3-Flash (Codex) & 33.7 & 59.1 & 18.4 & 34.1 & 27.3 & 31.8 & 13.8 & 32.3 & 4.1 & 15.8 & 26.1 & 28.5 & 14.1 & 31.3 & 10.5 & 26.1 & 25.9 & 29.9 \\
    MiMo-V2.6-Pro (Codex) & 34.1 & 66.3 & 21.4 & 39.7 & 27.9 & 32.1 & 7.3 & 22.5 & 0.1 & 4.8 & 14.4 & 25.4 & 11.7 & 22.7 & 7.8 & 28.6 & 28.3 & 29.9 \\
    \bottomrule
  \end{tabular}}
  \caption{\textbf{Full three-tier six-dimension breakdown over all 137 clips (0--100 scale, Neon-J).} Missing or rejected runs are scored $0.0$, matching Table~\ref{tab:main_leaderboard} and Figure~\ref{fig:radar}. Under continuous macro scoring, VFX is the lowest checklist dimension across all seven agents, including on the 84-clip common subset where all four dimensions apply; under dimension-level strict scoring in Table~\ref{tab:strict_leaderboard}, Cam scores lowest due to denser per-clip checks (19.4 vs.\ 7.1 for VFX).}
  \label{tab:app_dims}
\end{table*}

\begin{table*}[ht]
  \centering
  \resizebox{\textwidth}{!}{%
  \scriptsize
  \setlength{\tabcolsep}{3.6pt}
  \begin{tabular}{@{}lccc|c|ccc|ccc|ccc@{}}
    \toprule
    \multirow{2}{*}{\textbf{Agent}} & \multicolumn{3}{c|}{\textbf{Verified Deliveries (/137)}} & \multirow{2}{*}{\textbf{Paired $n$}} & \multicolumn{3}{c|}{\textbf{Paired Overall}} & \multicolumn{3}{c|}{\textbf{Paired Cam}} & \multicolumn{3}{c}{\textbf{Paired Sem}} \\
    & T0 & T1 & T2 & & T0 & T1 & T2 & T0 & T1 & T2 & T0 & T1 & T2 \\
    \midrule
    GPT-6.2-Sol (Codex) & 136 & \textbf{137} & \textbf{137} & \textbf{136} & \textbf{87.6} & \textbf{82.9} & \textbf{79.4} & \textbf{97.1} & \textbf{83.4} & \textbf{74.2} & \textbf{97.9} & 88.2 & 90.0 \\
    Gemini 4 Neon (Antigravity) & \textbf{137} & 136 & \textbf{137} & \textbf{136} & 81.3 & 77.3 & 74.8 & 93.9 & 78.3 & 66.9 & 96.8 & \textbf{88.6} & \textbf{90.2} \\
    Kimi-K3.1-Pro (Codex) & 135 & 127 & \textbf{137} & 125 & 65.8 & 41.0 & 44.6 & 77.2 & 32.0 & 30.8 & 85.9 & 45.2 & 62.1 \\
    DeepSeek-V4.1-Flash-1017 (Codex) & 135 & 91 & 136 & 89 & 57.0 & 45.7 & 43.2 & 65.7 & 38.9 & 31.2 & 75.8 & 46.7 & 55.4 \\
    Step-5-Preview (Codex) & 126 & 127 & 130 & 110 & 36.3 & 20.6 & 26.4 & 40.6 & 13.4 & 17.4 & 40.2 & 13.5 & 31.6 \\
    GLM-5.3-Flash (Codex) & 133 & 134 & 133 & 127 & 33.4 & 20.8 & 24.1 & 35.4 & 14.0 & 14.8 & 35.5 & 16.4 & 27.0 \\
    MiMo-V2.6-Pro (Codex) & 136 & 136 & 136 & 134 & 34.6 & 9.6 & 22.3 & 34.3 & 7.3 & 11.6 & 40.0 & 4.8 & 28.7 \\
    \bottomrule
  \end{tabular}}
  \caption{\textbf{Per-tier delivery counts and per-agent paired same-video scores (0--100, Neon-J).} Each row's paired columns restrict to the $n$ source clips verified across all three tiers by that agent, separating timeout loss from delivered quality.}
  \label{tab:app_paired}
\end{table*}

\paragraph{Clustered Confidence Intervals and Common-Valid Intersection.}
Table~\ref{tab:app_bootstrap} reports 137-clip clustered bootstrap 95\% confidence intervals (CIs) over 10,000 resamples alongside the seven-agent common-valid intersection. Every adjacent continuous leaderboard margin is significant at $p < 0.0001$ except Step-5-Preview versus GLM-5.3-Flash at $p = 0.447$, and the macro open--closed gap is $47.44$ with a 95\% CI of $[46.15, 48.74]$. On the All-3 common-valid intersection, exact seven-agent macro rankings hold with a $>26$-point proprietary lead even with all timeouts removed.

\begin{table*}[ht]
  \centering
  \resizebox{\textwidth}{!}{%
  \scriptsize
  \setlength{\tabcolsep}{3.8pt}
  \begin{tabular}{@{}lcc|cccc|c@{}}
    \toprule
    \multirow{2}{*}{\textbf{Agent}} & \multicolumn{2}{c|}{\textbf{137-Clip Clustered Bootstrap [95\% CI]}} & \multicolumn{4}{c|}{\textbf{7-Agent Common-Valid Continuous}} & \textbf{All-3 Strict} \\
    & Macro Continuous & Macro Strict & T0 ($n{=}119$) & T1 ($n{=}80$) & T2 ($n{=}124$) & All-3 ($n{=}63$) & All-3 ($n{=}63$) \\
    \midrule
    GPT-6.2-Sol (Codex) & \textbf{83.14} [81.91, 84.37] & \textbf{59.06} [55.95, 62.18] & \textbf{87.5} & \textbf{83.1} & \textbf{79.4} & \textbf{83.4} & \textbf{59.2} \\
    Gemini 4 Neon (Antigravity) & 77.66 [76.20, 79.15] & 50.27 [47.11, 53.41] & 81.2 & 77.9 & 74.7 & 77.6 & 52.6 \\
    Kimi-K3.1-Pro (Codex) & 48.90 [46.80, 50.99] & 16.43 [14.04, 18.93] & 65.5 & 40.7 & 44.5 & 51.1 & 18.3 \\
    DeepSeek-V4.1-Flash-1017 (Codex) & 42.91 [40.83, 45.04] & 12.67 [10.60, 14.81] & 56.7 & 46.0 & 42.8 & 49.0 & 14.9 \\
    Step-5-Preview (Codex) & 25.71 [24.04, 27.43] & 4.52 [3.36, 5.79] & 36.8 & 20.7 & 26.3 & 28.7 & 5.2 \\
    GLM-5.3-Flash (Codex) & 25.23 [23.61, 26.87] & 3.39 [2.21, 4.72] & 33.6 & 21.7 & 24.0 & 27.6 & 3.7 \\
    MiMo-V2.6-Pro (Codex) & 22.03 [20.58, 23.55] & 4.02 [2.88, 5.31] & 35.4 & 10.7 & 22.4 & 24.3 & 5.0 \\
    \bottomrule
  \end{tabular}}
  \caption{\textbf{Clustered bootstrap 95\% confidence intervals over 137 clips and seven-agent common-valid scores (0--100, Neon-J).} All adjacent continuous margins reach $p < 0.0001$ except Step-5-Preview vs.\ GLM-5.3-Flash, and All-3 common-valid macro rankings match Table~\ref{tab:main_leaderboard} identically.}
  \label{tab:app_bootstrap}
\end{table*}

\paragraph{Full-Task All-Check Pass Rates.}
While Table~\ref{tab:strict_leaderboard} reports dimension-level strict scores so open-weight agents remain distinguishable, Table~\ref{tab:app_task_strict} provides the stricter full-task all-check pass rate, requiring every applicable checklist item across all four dimensions of a task to pass simultaneously. Even GPT-6.2-Sol clears only 20.9\% of all 411 tasks and just 3.6\% on T2, while four of the five open-weight systems pass 0.0\%.

\begin{table}[ht]
  \centering
  \footnotesize
  \setlength{\tabcolsep}{3.6pt}
  \begin{tabular}{@{}lcccc@{}}
    \toprule
    \textbf{Agent} & \textbf{T0} & \textbf{T1} & \textbf{T2} & \textbf{All (/411)} \\
    \midrule
    GPT-6.2-Sol & \textbf{47.4\%} & \textbf{11.7\%} & \textbf{3.6\%} & \textbf{20.9\%} (86) \\
    Gemini 4 Neon & 33.6\% & 7.3\% & 0.0\% & 13.6\% (56) \\
    Kimi-K3.1-Pro & 3.6\% & 0.0\% & 0.0\% & 1.2\% (5) \\
    \makecell[l]{DeepSeek-V4.1-\\Flash-1017} & 0.0\% & 0.0\% & 0.0\% & 0.0\% (0) \\
    Step-5-Preview & 0.0\% & 0.0\% & 0.0\% & 0.0\% (0) \\
    GLM-5.3-Flash & 0.0\% & 0.0\% & 0.0\% & 0.0\% (0) \\
    MiMo-V2.6-Pro & 0.0\% & 0.0\% & 0.0\% & 0.0\% (0) \\
    \bottomrule
  \end{tabular}
  \caption{\textbf{Full-task all-check pass rates.} Share of 137 per-tier and 411 total tasks passing 100\% of applicable checks across Cam, Cut, VFX, and Sem.}
  \label{tab:app_task_strict}
\end{table}

\paragraph{Stage~I Backbone and Stage~II Dual-Model Calibration Impact.}
All four Stage~I synthesis agents were powered by Gemini~4~Neon. During Stage~II blind cross-critique (\S\ref{sec:pipeline}), GPT-6.3-Astra and Gemini~4~Neon audited all 11,487 draft checklist items across 137 clips. Combining automated dual-model convergence with 60 escalated human adjudications, Stage~II retained 3,702 items, refined 7,672 items, and deleted 113 ambiguous or hallucinated items alongside 3,184 synchronized \textit{prompt.txt} updates, yielding 11,374 unique checks. All seven agents were evaluated on T0 using this finalized Stage~II \textit{prompt.txt} release, eliminating false-negative penalties from hallucinated checks while leaving the checklist-independent Vis rubric unchanged. Notably, in Table~\ref{tab:app_dims}, both proprietary leaders gain on Vis in pure-video T1 over guided T0, by $+5.2$ for GPT-6.2-Sol and $+8.1$ for Gemini~4~Neon, even as other dimensions decline. Removing lengthy shot-by-shot text lets proprietary agents align palette, composition, and visual craft more directly to reference frames.

\paragraph{T2 Structured Asset Group Comparison.}
Table~\ref{tab:app_assets} partitions all 137 T2 clips into the 31 tasks accompanied by structured data or vector assets (\textit{copy.json}, \textit{data.json}, or \textit{brand\_logo.svg}) versus the 106 asset-free clips, scoring missing or rejected runs as $0.0$. Across these two distinct clip subsets, every agent scores 1.0 to 6.8 points higher on the asset-bearing group. Because the two groups cover different source clips, these differences represent group-level associations rather than same-clip causal ablations.

\begin{table}[ht]
  \centering
  \footnotesize
  \setlength{\tabcolsep}{4.0pt}
  \begin{tabular}{@{}lccc@{}}
    \toprule
    \textbf{Agent} & \textbf{With (31)} & \textbf{No (106)} & $\Delta$ \\
    \midrule
    GPT-6.2-Sol & \textbf{83.2} & \textbf{78.3} & $+4.9$ \\
    Gemini 4 Neon & 80.1 & 73.3 & $\mathbf{+6.8}$ \\
    Kimi-K3.1-Pro & 46.5 & 43.5 & $+3.0$ \\
    DeepSeek-V4.1-Flash-1017 & 46.7 & 41.0 & $+5.7$ \\
    Step-5-Preview & 27.7 & 23.9 & $+3.8$ \\
    GLM-5.3-Flash & 23.9 & 22.9 & $+1.0$ \\
    MiMo-V2.6-Pro & 24.6 & 21.6 & $+3.1$ \\
    \bottomrule
  \end{tabular}
  \caption{\textbf{T2 continuous overall scores (0--100, Neon-J) by structured asset availability.} Compares 31 clips with structured assets against 106 without; differences ($\Delta$) are computed from unrounded values.}
  \label{tab:app_assets}
\end{table}

\begin{figure*}[ht]
  \centering
  \includegraphics[width=1\textwidth]{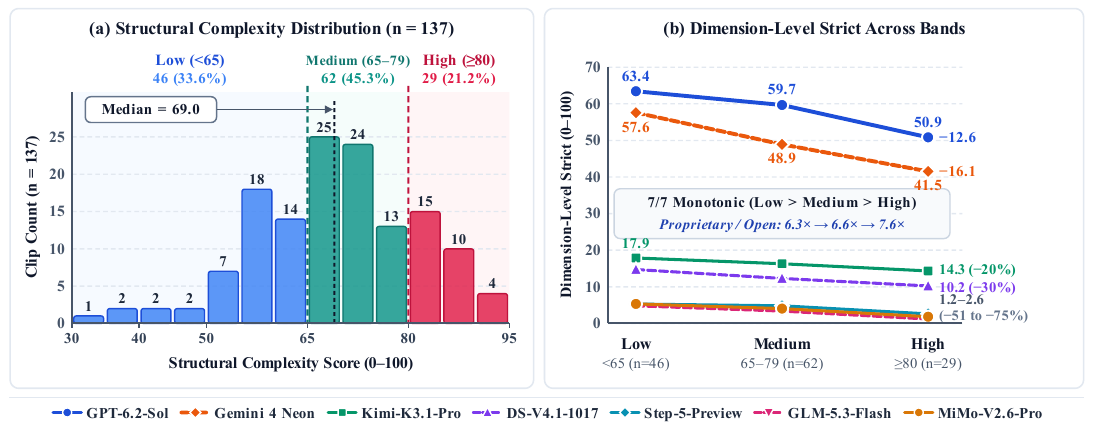}
  \caption{\textbf{Structural complexity distribution and performance scaling.} (a)~Distribution of objective 0--100 structural complexity scores across all 137 clips partitioned into Low ($c < 65$), Medium ($65 \le c \le 79$), and High ($c \ge 80$) bands. (b)~Macro dimension-level strict scores decline monotonically for all seven agents as complexity scales, widening the proprietary-to-open ratio from $6.3\times$ to $7.6\times$.}
  \label{fig:complexity}
\end{figure*}

\paragraph{Performance Scaling Across Structural Complexity.}
Figure~\ref{fig:complexity} and Table~\ref{tab:app_complexity} evaluate all seven agents across the Low, Medium, and High structural complexity bands defined in Appendix~\ref{app:taxonomy}. Every agent shows a strictly monotonic decline in macro dimension-level strict score from Low to High complexity. Among proprietary leaders, GPT-6.2-Sol drops by 12.6 points from 63.4 to 50.9, and Gemini~4~Neon drops by 16.1 points from 57.6 to 41.5. On T2, mean proprietary strict score compresses from 49.3 on Low clips to 29.2 on High clips. The three lowest-scoring open-weight agents, Step-5-Preview, GLM-5.3-Flash, and MiMo-V2.6-Pro, suffer steeper relative drops of 50.9\% to 74.7\%, falling to 1.2--2.6 on High clips. By contrast, continuous scores decline gently by 1.8 to 6.1 points because partial credit on routine shots masks localized slips, whereas strict scoring exposes compounding errors as shot count and VFX density scale. Dimension-level slicing on the full 137-clip basis confirms that proprietary agents maintain stable Sem (91.0--92.2) and Eng (80.0--81.7) across all bands, losing ground mainly on Cam (85.8 to 77.1), VFX (79.0 to 74.9), and Vis (72.8 to 66.8). Because High clips average 53.4 checks versus 31.3 on Low clips, dimension-level all-pass probability naturally falls as constraint count grows. As open-weight scores approach zero on High clips, the absolute strict gap narrows from 50.9 to 40.1 points while the proprietary-to-open ratio widens from $6.3\times$ on Low to $6.6\times$ on Medium and $7.6\times$ on High, showing how dense multi-shot requirements preserve relative separation at the frontier.

\begin{table*}[ht]
  \centering
  \small
  \setlength{\tabcolsep}{7.0pt}
  \begin{tabular}{@{}lccc|cccc@{}}
    \toprule
    \multirow{2}{*}{\textbf{Agent}} & \multicolumn{3}{c|}{\textbf{Continuous Overall}} & \multicolumn{4}{c}{\textbf{Dimension-Level Strict}} \\
    & Low & Medium & High & Low & Medium & High & $\Delta_{\text{L}\to\text{H}}$ \\
    \midrule
    GPT-6.2-Sol (Codex) & \textbf{84.9} & \textbf{82.5} & \textbf{81.6} & \textbf{63.4} & \textbf{59.7} & \textbf{50.9} & $-12.6$ \\
    Gemini 4 Neon (Antigravity) & 81.1 & 76.4 & 75.0 & 57.6 & 48.9 & 41.5 & $-16.1$ \\
    Kimi-K3.1-Pro (Codex) & 50.2 & 48.5 & 47.5 & 17.9 & 16.3 & 14.3 & $-3.5$ \\
    DeepSeek-V4.1-Flash-1017 (Codex) & 43.0 & 43.7 & 41.1 & 14.7 & 12.3 & 10.2 & $-4.5$ \\
    Step-5-Preview (Codex) & 25.5 & 27.1 & 23.2 & 5.3 & 4.8 & 2.6 & $-2.7$ \\
    GLM-5.3-Flash (Codex) & 26.0 & 25.8 & 22.9 & 4.8 & 3.4 & 1.2 & $-3.6$ \\
    MiMo-V2.6-Pro (Codex) & 21.9 & 23.0 & 20.1 & 5.3 & 4.1 & 1.9 & $-3.5$ \\
    \midrule
    \textit{Proprietary Mean (2)} & \textit{83.0} & \textit{79.5} & \textit{78.3} & \textit{60.5} & \textit{54.3} & \textit{46.2} & $-$\textit{14.3} \\
    \textit{Open-Weight Mean (5)} & \textit{33.3} & \textit{33.6} & \textit{31.0} & \textit{9.6} & \textit{8.2} & \textit{6.0} & $-$\textit{3.6} \\
    \bottomrule
  \end{tabular}
  \caption{\textbf{Macro continuous and dimension-level strict scores (0--100, Neon-J) across structural complexity bands.} Covers Low ($n=46$), Medium ($n=62$), and High ($n=29$) bands; differences ($\Delta_{\text{L}\to\text{H}}$) are computed from unrounded values.}
  \label{tab:app_complexity}
\end{table*}

\paragraph{Controlling for Checklist Length and Complexity Definition.}
More complex clips contain more checklist items, and Equation~\ref{eq:complexity} incorporates item counts directly. To ensure our strict-score gap and complexity decay are not artifacts of checklist length, Table~\ref{tab:app_complexity_norm} adds two controls: $\mathrm{Strict}@k{=}5$, which equalizes item count by computing the all-pass probability of a random five-item subset per dimension, and a purely physical complexity index $c_{\text{phys}}$ built solely from structural category, shot count, and duration. Equalizing length via $\mathrm{Strict}@k{=}5$ or relaxing the pass threshold to $\mathrm{Strict}@80\%$ preserves exact seven-agent strict rankings, with open--closed ratios of $2.4\times$--$10.9\times$ under $\mathrm{Strict}@k{=}5$ and $2.4\times$--$12.7\times$ under $\mathrm{Strict}@80\%$. Under $c_{\text{phys}}$, High-complexity clips still reduce open-weight $\mathrm{Strict}@k{=}5$ across all five models, confirming genuine difficulty scaling beyond checklist density.

\begin{table*}[ht]
  \centering
  \resizebox{\textwidth}{!}{%
  \footnotesize
  \setlength{\tabcolsep}{4.0pt}
  \begin{tabular}{@{}lccc|ccc|ccc@{}}
    \toprule
    \multirow{2}{*}{\textbf{Agent}} & \multicolumn{3}{c|}{\textbf{Normalized Strict (Macro)}} & \multicolumn{3}{c|}{\textbf{$c_{\text{phys}}$ Continuous}} & \multicolumn{3}{c}{\textbf{$c_{\text{phys}}$ $\mathrm{Strict}@k{=}5$}} \\
    & Orig. & $@k{=}5$ & $@80\%$ & Low & Medium & High & Low & Medium & High \\
    \midrule
    GPT-6.2-Sol (Codex) & \textbf{59.1} & \textbf{70.3} & \textbf{76.7} & \textbf{83.0} & \textbf{84.3} & \textbf{82.2} & \textbf{70.2} & \textbf{72.4} & \textbf{68.2} \\
    Gemini 4 Neon (Antigravity) & 50.3 & 63.0 & 69.9 & 75.9 & 79.7 & 77.4 & 59.9 & 66.7 & 62.6 \\
    Kimi-K3.1-Pro (Codex) & 16.4 & 26.4 & 28.9 & 49.8 & 50.9 & 46.1 & 27.6 & 29.5 & 22.1 \\
    DeepSeek-V4.1-Flash-1017 (Codex) & 12.7 & 21.6 & 23.0 & 45.1 & 43.6 & 40.1 & 24.4 & 22.8 & 17.6 \\
    Step-5-Preview (Codex) & 4.5 & 7.9 & 8.4 & 26.5 & 27.7 & 23.1 & 9.4 & 9.4 & 4.9 \\
    GLM-5.3-Flash (Codex) & 3.4 & 6.4 & 6.0 & 26.2 & 26.8 & 22.8 & 7.6 & 7.2 & 4.5 \\
    MiMo-V2.6-Pro (Codex) & 4.0 & 6.9 & 6.5 & 22.7 & 24.4 & 19.0 & 7.9 & 8.6 & 4.2 \\
    \bottomrule
  \end{tabular}}
  \caption{\textbf{Length-controlled strict scores and purely physical complexity scaling (0--100, Neon-J).} $\mathrm{Strict}@k{=}5$ equalizes checklist length across dimensions; $c_{\text{phys}}$ omits checklist counts across balanced tertiles of 46, 45, and 46 clips. Both controls preserve exact seven-agent strict rankings.}
  \label{tab:app_complexity_norm}
\end{table*}

\paragraph{Visual Self-Review Trajectory and Runtime Audit (2,772 Verified Runs).}
Table~\ref{tab:app_traj} reports full trajectory and wall-clock statistics across all 2,772 verified runs, matching Figure~\ref{fig:gap_anatomy}(a). Across 99.5\% to 100\% of verified runs, agents inspect self-rendered frames and execute follow-up code edits; open-weight agents run $1\times$--$9\times$ as many revision cycles and spend $1.6\times$--$5.5\times$ longer in wall time than GPT-6.2-Sol, yet retain widespread visual and engineering defects.

\twocolumn[{%
  \begin{center}
  \settabcap
  \resizebox{\textwidth}{!}{%
  \footnotesize
  \setlength{\tabcolsep}{4.2pt}
  \begin{tabular}{@{}lcccccc@{}}
    \toprule
    \textbf{Agent} & \makecell{\textbf{Valid}\\\textbf{Runs}} & \makecell{\textbf{Inspect \&}\\\textbf{Revise (\%)}} & \makecell{\textbf{Self Frames}\\\textbf{(Mean / Med.)}} & \makecell{\textbf{Cycles}\\\textbf{(Mean / Med.)}} & \makecell{\textbf{Wall Time (min)}\\\textbf{(Mean / Med.\ / P90)}} & \makecell{\textbf{Activity / Ref.}\\\textbf{(Log Telemetry)}} \\
    \midrule
    \rowcolor{gray!12} \multicolumn{7}{@{}l}{\textit{Proprietary Frontier Agents}} \\
    GPT-6.2-Sol (Codex) & 410 & 100.0 & 45.1 / 40.0 & 8.5 / 8.0 & 35.0 / 32.9 / 46.8 & 100.0\% ref.\ FFmpeg \\
    Gemini 4 Neon (Antigravity) & 410 & 100.0 & 30.6 / 29.0 & 6.3 / 6.0 & 53.6 / 46.9 / 85.9 & 94.6\% ref.\ FFmpeg \\
    \midrule
    \rowcolor{gray!12} \multicolumn{7}{@{}l}{\textit{Open-Weight Frontier Agents}} \\
    Kimi-K3.1-Pro (Codex) & 399 & 100.0 & 41.4 / 32.0 & 12.2 / 9.0 & 191.0 / 178.3 / 318.7 & 94.7 turns / 50.8 images \\
    DeepSeek-V4.1-Flash-1017 (Codex) & 362 & 100.0 & 229.3 / 136.5 & 59.6 / 33.0 & 151.7 / 122.7 / 322.1 & 389.4 turns / 278.5 images \\
    Step-5-Preview (Codex) & 383 & 100.0 & 62.4 / 51.0 & 29.9 / 24.0 & 146.6 / 127.2 / 263.2 & 247.6 turns / 73.7 images \\
    GLM-5.3-Flash (Codex) & 400 & 100.0 & 31.8 / 28.0 & 12.1 / 10.0 & 126.7 / 95.1 / 295.3 & 102.3 turns / 35.7 images \\
    MiMo-V2.6-Pro (Codex) & 408 & 99.5 & 24.9 / 23.0 & 8.4 / 8.0 & 54.4 / 50.7 / 89.0 & 74.5 turns / 30.1 images \\
    \bottomrule
  \end{tabular}}
  \caption{\textbf{Trajectory, frame-inspection, and wall-clock runtime statistics across all 2,772 verified runs.} Inspect \& Revise counts verified runs viewing at least one self-rendered frame before editing or re-rendering. Mean tokens per run are 9.64M input with 9.46M cached and 84.1k output for GPT-6.2-Sol, and 0.68M fresh plus 8.84M cached input and 180.2k output for Gemini~4~Neon. The rightmost column reports the share of runs invoking FFmpeg on \textit{reference.mp4} for proprietary logs and mean turns / viewed images per run for open-weight Codex logs.}
  \label{tab:app_traj}
  \end{center}
  \vspace{8pt}
}]

\section{Runtime Configuration, Automated Checks, and Judge Execution}
\label{app:gates}

\paragraph{Sandbox Runtime and Framework Configuration.}
Table~\ref{tab:app_runtime} summarizes the execution environment and operational budgets shared across all 2,877 runs. Each task executes inside an isolated, network-disabled 8-core CPU Linux container with a 6-hour (21,600\,s) wall-clock limit and no fixed interaction turn or token cap. Runs that fail to deliver a valid video within the 6-hour budget are recorded as undelivered and scored $0.0$. The reference clip (\textit{reference.mp4}) is mounted at an agent-readable path inside the workspace, allowing every agent to inspect video frames autonomously via sandbox tools such as FFmpeg or Python without internet access. Gemini~4~Neon executes under Antigravity while the other six models execute under Codex, so all benchmark comparisons characterize end-to-end agent systems.

\paragraph{Program and Anti-Copy Checks.}
Program checks G1--G8 enforce eight automated validity rules: editable source files archived via symlink-safe extraction (G1), decodable H.264/MP4 playback (G2--G3), exact resolution and frame rate matching \textit{spec.json} (G4--G5), duration tolerance (G6), and adaptive upper bounds on total black frames (G7) and longest static freeze (G8) calibrated against \textit{reference.mp4}. Dual-factor anti-copy checks audit source code on T0 and T1, permitting frame inspection while blocking direct stream reuse or OpenCV pixel tracing. On T2, they pair pixel correlation with source auditing, blocking \textit{reference.mp4} embedding or \textit{anchors/} pasting while allowing structured \textit{assets/}. Table~\ref{tab:app_gates} summarizes all 2,877 evaluation runs across the seven agents: 2,772 deliveries, or 96.4\%, pass all automated checks, 94 fail to deliver within the sandbox budget, 9 fail program checks, mainly G8 static freezes, and 2 are intercepted for copying, both auto-traced polygon dumps by DeepSeek-V4.1-Flash-1017.

\begin{table}[t]
  \centering
  \footnotesize
  \setlength{\tabcolsep}{3.2pt}
  \begin{tabular}{@{}l>{\raggedright\arraybackslash}p{4.95cm}@{}}
    \toprule
    \textbf{Component} & \textbf{Configuration} \\
    \midrule
    Sandbox Compute & Offline (no internet) 8-core CPU Linux container; pre-installed Python, Node.js, FFmpeg, Playwright/Chromium, Canvas, Three.js, Cairo, Pillow, Manim, Blender, plus DejaVu, Liberation, and Noto fonts. \\
    Per-Task Budget & 6-hour (21,600\,s) wall-clock timeout; no fixed turn limit or token cap. \\
    Video Access & \textit{reference.mp4} mounted in agent workspace; agents autonomously extract and inspect frames via FFmpeg or Python. \\
    Agent Frameworks & Antigravity (Gemini~4~Neon); Codex (GPT-6.2-Sol and all 5 open-weight models). \\
    Judge Execution & Single-session VFX$\to$Cam$\to$Cut$\to$Sem$\to$Eng plus position-swapped averaging for Vis; per-dimension judge timeout 3,600\,s (7,200\,s for Cam). \\
    \bottomrule
  \end{tabular}
  \caption{\textbf{Sandbox runtime, execution budget, and framework configuration for \bench{} evaluation.}}
  \label{tab:app_runtime}
\end{table}

\begin{table}[htb]
  \centering
  \footnotesize
  \setlength{\tabcolsep}{2.8pt}
  \begin{tabular}{@{}lcccc@{}}
    \toprule
    \textbf{Agent} & \textbf{Valid} & \textbf{Undelivered} & \textbf{Program} & \textbf{Copy} \\
    \midrule
    GPT-6.2-Sol & 410 & 0 & 1 & 0 \\
    Gemini 4 Neon & 410 & 1 & 0 & 0 \\
    Kimi-K3.1-Pro & 399 & 11 & 1 & 0 \\
    \makecell[l]{DeepSeek-V4.1-\\Flash-1017} & 362 & 46 & 1 & 2 \\
    Step-5-Preview & 383 & 27 & 1 & 0 \\
    GLM-5.3-Flash & 400 & 7 & 4 & 0 \\
    MiMo-V2.6-Pro & 408 & 2 & 1 & 0 \\
    \midrule
    \textbf{Total (2,877)} & \textbf{2,772} & \textbf{94} & \textbf{9} & \textbf{2} \\
    \bottomrule
  \end{tabular}
  \caption{\textbf{Automated validity and anti-copy check breakdown across all 2,877 runs.} Covers 7 agents $\times$ 411 tasks.}
  \label{tab:app_gates}
\end{table}

\paragraph{Single-Session Judging Schedule and Debiased Vis.}
To balance rigor and throughput, our judge evaluates each video in a single session following the fixed order VFX $\to$ Cam $\to$ Cut $\to$ Sem $\to$ Eng. Grading the strictest dynamic effects dimension first prevents leniency anchoring from easier structural checks; on a 10-clip calibration suite, this schedule matches isolated per-dimension sessions at 95.85\% item agreement while running $3.1\times$ faster. For Vis, we evaluate a 9-frame reference contact sheet, a 9-frame candidate contact sheet, and a composite sheet of three matched high-resolution crops (plus T2 visual anchors) using position-swapped averaging, reversing reference and candidate order to neutralize position bias. For Eng, a deterministic CPU scan inspects 100\% of frames using 95th-percentile active frame differences to flag frozen spans and glitches before the VLM verifies all five engineering diagnostics.

\section{Pre-Release Verification and Blind Judge Isolation}
\label{app:sanitization}

Before benchmark release, Stage~II enforces six deterministic verification checks across all 137 clips to guarantee structural integrity, cross-tier consistency, and zero leakage:
\begin{enumerate}[leftmargin=1.3em, itemsep=1pt, topsep=2pt]
  \item \textit{Schema validation} verifies complete, well-formed JSON specifications, readable media assets, and valid timestamp bounds matching \textit{spec.json}.
  \item \textit{Falsifiability checks} confirm that every checklist item specifies concrete visual observables, explicit timestamps, and an unambiguous inspection procedure rather than vague aesthetic adjectives.
  \item \textit{Bidirectional synchronization} asserts full coverage between \textit{prompt.txt} and the T0/T1 checklists so no scored motion or semantic detail is hidden from guided agents.
  \item \textit{T2 parity validation} verifies one-to-one alignment between T0/T1 and T2 structural items across Cam, Cut, VFX (except one source-only VFX item omitted in T2), and core Sem, alongside explicit zero-residual and asset checks where applicable.
  \item \textit{Cross-tier leakage screening} scans all public task inputs to confirm zero evaluation checklists, judge rubrics, or source-theme contamination leak into agent-facing materials.
  \item \textit{End-to-end execution checks} confirm that every clip's target resolution, frame rate, and duration specification is deterministically reproducible inside our offline CPU container.
\end{enumerate}

During model evaluation, strict blind judge isolation protects scoring objectivity against prompt cues and metadata leakage. All structural and semantic judge prompts enforce a strict neutrality rule that forbids tier identifiers (T0/T1/T2), dimension labels, and cross-dimension pointers. Before invoking any judge model, the evaluation runner deterministically strips all internal authoring fields (\textit{ref\_at}, \textit{source\_id}, \textit{origin}, \textit{delta\_source}, \textit{basis}, \textit{req}, and \textit{family}) from each checklist JSON and asserts zero residual metadata. Combined with the single-session judging order in Appendix~\ref{app:gates} and position-swapped averaging for Vis in Appendices~\ref{app:gates} and~\ref{app:example}, these safeguards ensure that every benchmark score reflects genuine programmatic video synthesis capability rather than hidden prompt artifacts or shortcuts.

\FloatBarrier

\onecolumn
\section{Complete Three-Tier Task Cases}
\label{app:example}

This appendix documents the complete task specification provided to evaluated coding agents and judges across all three tiers. We first present the exact agent task instructions for T0, T1, and T2 (Table~\ref{tab:app_instructions}) and the full five-level quality grading rubrics for Vis and Eng (Table~\ref{tab:app_quality_prompts}). We then showcase two complete benchmark clips, Case~1 (3D Astronomy Explainer, 3D Render, 34/35 checks) and Case~2 (Flat-Vector UI Showcase, Flat Vector with structured assets, 54/57 checks), displaying both their visual input cards (Figures~\ref{fig:case1} and~\ref{fig:case2}) and every metadata-stripped judge checklist item (Tables~\ref{tab:case1_full} and~\ref{tab:case2_full}).

\subsection{Agent Task Instructions Across T0, T1, and T2}

\begin{table}[ht]
  \centering
  \footnotesize
  \setlength{\tabcolsep}{5pt}
  \renewcommand{\arraystretch}{1.12}
  \begin{tabular}{@{}>{\raggedright\arraybackslash}p{2.2cm}>{\raggedright\arraybackslash}p{13.4cm}@{}}
    \toprule
    \textbf{Tier / Section} & \textbf{Instruction Specification Provided to the Evaluated Coding Agent} \\
    \midrule
    \textbf{T0 Instruction} \newline (\textit{Prompt-Guided Recreation}) &
    \textbf{Role \& Objective:} You are a video production engineer. The file \textit{prompt.txt} describes the complete shot-by-shot script of a real video, and \textit{reference.mp4} is the original reference video (read-only). Follow the script, verify execution fidelity against \textit{reference.mp4}, reproduce the entire video purely in code, and deliver both the rendered MP4 video and complete source project. \newline
    \textbf{Materials:} \textit{prompt.txt} (structured into \textit{[Overview]}, \textit{[Scenes]}, \textit{[Shot 1..N]}, \textit{[Shot Transitions]}), \textit{reference.mp4} (ground-truth execution benchmark), and \textit{spec.json} (resolution, frame rate, and target duration). \newline
    \textbf{Hard Constraints:} Use the script as specification and the reference video as execution benchmark; no fake execution (no replacing articulated motion with static cutout slides); no reuse of reference frames as textures, backgrounds, or picture-in-picture insets; self-inspect rendered frames segment by segment for clipping, overlap, flicker, cut-boundary glitches, or frozen motion before final delivery. \\
    \midrule
    \textbf{T1 Instruction} \newline (\textit{Pure-Video Recreation}) &
    \textbf{Role \& Objective:} You are a video production engineer. The file \textit{reference.mp4} is a complete reference video (read-only). Relying \textit{solely on this video}, reproduce it purely in code and deliver both the rendered MP4 video and complete source project. \newline
    \textbf{Materials:} \textit{reference.mp4} (inspectable via \textit{ffmpeg}/\textit{ffprobe}, scripts, and frame viewing) and \textit{spec.json} only (\textit{prompt.txt} is completely removed). \newline
    \textbf{Hard Constraints:} Match shot count, pacing, framing, push/pull/orbit camera moves, transition mechanics, VFX intensity, art style, and natural multi-joint or physical motion without downgrading to rigid 2D cutouts; zero reuse of reference video pixels; self-inspect output shot by shot before final delivery. \\
    \midrule
    \textbf{T2 Instruction} \newline (\textit{Controlled Theme Adaptation}) &
    \textbf{Role \& Objective:} Rebuild a new video purely in code from scratch given \textit{reference.mp4} and the controlled theme adaptation directory \textit{remix/}. \newline
    \textbf{Strict Inheritance vs.\ Strict Adaptation:} (1)~\textit{Strictly inherit from reference.mp4}: art style and craft level, shot structure and duration ratios, camera trajectories and parallax, transition mechanisms, natural motion mechanics, and VFX timing and complexity. (2)~\textit{Strictly replace or add per remix/}: theme, subjects, and scenes via \textit{theme}, \textit{entity\_mapping}, and \textit{anchors/}; palette via \textit{palette} and \textit{anchors/}; verbatim on-screen text via \textit{copy\_replacements} and \textit{copy\_additions} (and \textit{assets/copy.json}, \textit{data.json}, \textit{brand\_logo.svg} when present); 100\% elimination of \textit{forbidden\_residuals}. \newline
    \textbf{Precedence Order:} \textit{remix\_spec.json\#adaptation\_notes} $>$ remaining \textit{remix\_spec.json} + \textit{anchors/} + \textit{assets/} $>$ \textit{reference.mp4}. \newline
    \textbf{Hard Constraints:} Never paste raster \textit{reference.mp4} frames or \textit{anchors/*.png} into rendered frames or code; only structured JSON and vector SVG files in \textit{assets/} may be read in code; self-inspect output for motion fidelity, exact copy, zero residuals, and engineering cleanliness. \\
    \midrule
    \textbf{Shared Sandbox Environment \& Deliverables} &
    \textbf{Offline 8-Core CPU Container (no internet, no GPU):} Pre-installed Node.js 22 + Playwright headless Chromium (Canvas 2D, DOM/CSS, SVG, WebGL2/GLSL, Three.js, etc.), Python 3 (NumPy, Pillow, Cairo, Manim CE + LaTeX), Blender, and \textit{ffmpeg}/\textit{ffprobe}; local fonts only. \newline
    \textbf{Deliverables:} (1)~\textit{out/video.mp4} (H.264 matching \textit{spec.json}); (2)~\textit{src/} containing all reproducible source code. \\
    \bottomrule
  \end{tabular}
  \caption{\textbf{Complete coding agent task instructions across T0, T1, and T2.} All three tiers share an identical offline CPU sandbox and delivery contract while cleanly separating textual guidance, pure-video parsing, and controlled theme adaptation.}
  \label{tab:app_instructions}
\end{table}

\clearpage
\subsection{Complete Five-Level Quality Judge Rubrics (Vis and Eng)}

\begin{table}[!ht]
  \centering
  \footnotesize
  \setlength{\tabcolsep}{5pt}
  \renewcommand{\arraystretch}{1.12}
  \begin{tabular}{@{}>{\raggedright\arraybackslash}p{2.3cm}>{\raggedright\arraybackslash}p{13.3cm}@{}}
    \toprule
    \textbf{Dimension} & \textbf{Inputs, Evaluation Criteria, and Exact Five-Level Scoring Scale Provided to the Judge} \\
    \midrule
    \textbf{Vis} \newline (0.00--1.00) &
    \textbf{Judge Inputs (Position-Swapped Averaging):} A 9-frame reference contact sheet, a 9-frame candidate contact sheet, and a composite sheet of three paired high-resolution timestamp crops (plus \textit{anchor\_01.png} and \textit{anchor\_02.png} on T2), evaluated twice with reference and candidate order swapped and averaged. \newline
    \textbf{Four Evaluation Criteria:} (1)~\textit{Geometry, Silhouette \& Fine Detail}: fidelity of silhouettes, proportions, and detail richness; (2)~\textit{Surface Texture \& Materiality}: brushwork, material shading, and native text crispness; (3)~\textit{Color \& Lighting Fidelity}: palette, tonal depth, and cast shadows; (4)~\textit{Scene Space \& Composition}: depth layers, environmental density, and framing. \newline
    \textbf{Exact Five-Level Scale:} \textbf{1.00} = Meets benchmark in both craftsmanship and fidelity; \textbf{0.75} = Strong overall fidelity and solid craft with minor local shortfalls; \textbf{0.50} = Recognizably formed but clearly one level lower in craft or locally distorted; \textbf{0.25} = Amateur sketch level, flat geometric fills, or heavily off-model; \textbf{0.00} = Severely defective, blank, or completely unmatched. \\
    \midrule
    \textbf{Eng} \newline (0.00--1.00) &
    \textbf{Judge Inputs (Full-Resolution Sandbox Audit):} Candidate \textit{video.mp4}, \textit{reference.mp4} (to exempt intentional reference cadence or impact flashes), CPU 100\%-frame \textit{motion\_report.json}, and \textit{motion\_panorama.png}. Do not penalize artistic detail level or minor easing differences. \newline
    \textbf{Five Diagnostic Fields:} (1)~\textit{render artifacts} (\textit{none / minor / major}): interpenetration, broken geometry, tearing, duplicate clones; (2)~\textit{layout clipping} (\textit{none / minor / major}): unintended edge truncation, exposed backdrop seams, overlapping or garbled text; (3)~\textit{static slideshow} (\textit{none / local [1--2 segments] / half [3--5 segments] / full}): frozen segments, pure cross-fades, or rigid flat-cutout sliding; (4)~\textit{temporal stability} (\textit{none / minor / major}): unexempted flicker, pops, or mid-motion stalls; (5)~\textit{cut hygiene} (\textit{none / minor / major}): unintended black/white flash frames or half-frame residuals at cuts. \newline
    \textbf{Exact Five-Level Mapping:} \textbf{1.00} = all 5 diagnostics \textit{none}; \textbf{0.75} = no \textit{major} defects and \textit{static slideshow} not \textit{half/full}, only 1--2 \textit{minor/local}; \textbf{0.50} = exactly 1 \textit{major}, or \textit{static slideshow} = \textit{half}, or $\ge 3$ \textit{minor/local}; \textbf{0.25} = \textit{static slideshow} = \textit{full} or $\ge 2$ \textit{major}; \textbf{0.00} = virtually frozen, black-screened, or unwatchable (when multiple conditions apply, the lowest matching score governs). \\
    \bottomrule
  \end{tabular}
  \caption{\textbf{Complete judge prompt specifications for Vis and Eng.} Paired with the binary checklist rubrics in Tables~\ref{tab:case1_full} and~\ref{tab:case2_full}, these five-level rubrics complete the six-dimension evaluation protocol for every task.}
  \label{tab:app_quality_prompts}
\end{table}

\clearpage
\subsection{Case 1: 3D Astronomy Explainer}

\begin{center}
  \setfigcap
  \includegraphics[width=\textwidth]{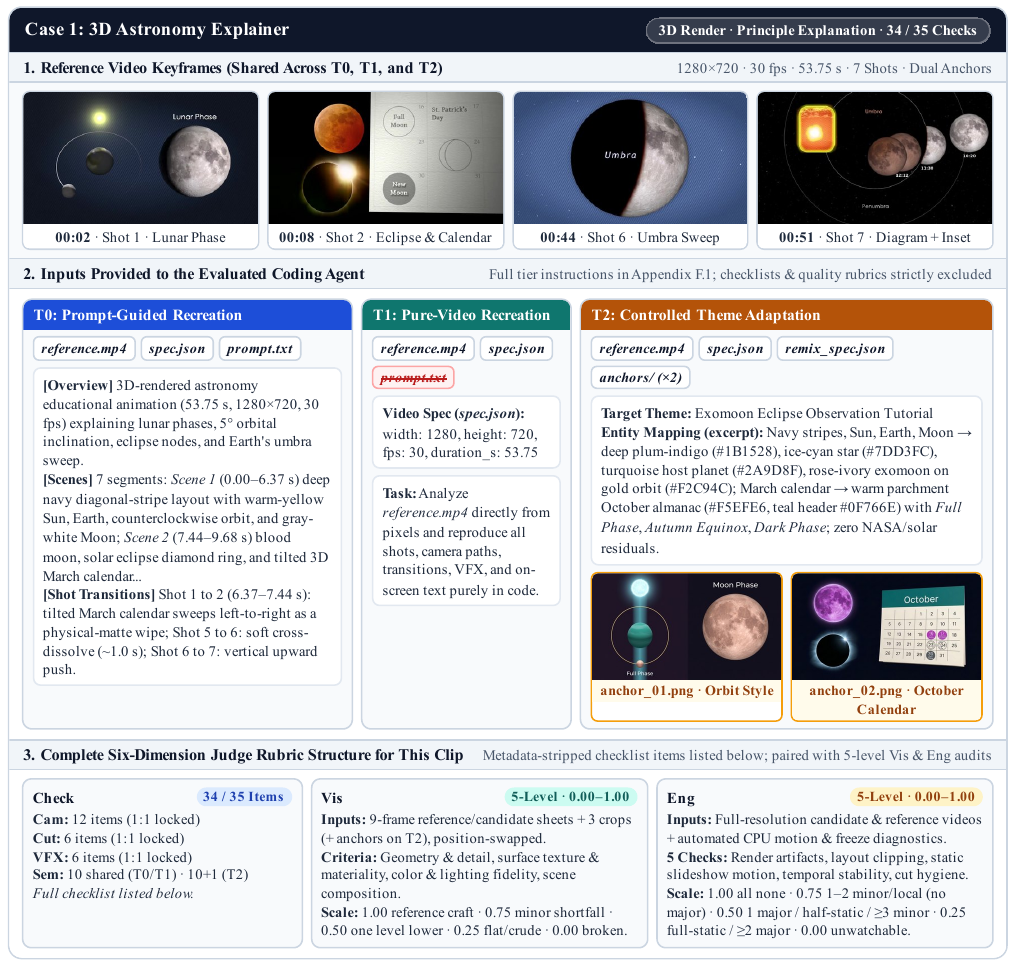}
  \caption{\textbf{Case 1 visual overview: 3D Astronomy Explainer.} Reference keyframes, exact T0/T1/T2 inputs provided to the coding agent (including \textit{prompt.txt}, \textit{spec.json}, \textit{remix\_spec.json}, and dual visual anchors), and complete six-dimension evaluation rubric structure.}
  \label{fig:case1}
\end{center}

{\scriptsize
\setlength{\tabcolsep}{4pt}
\renewcommand{\arraystretch}{1.12}
\begin{longtable}{@{}>{\raggedright\arraybackslash}p{1.15cm}>{\raggedright\arraybackslash}p{7.08cm}>{\raggedright\arraybackslash}p{7.08cm}@{}}
\caption{\textbf{Complete metadata-stripped judge checklists for Case 1 (3D Astronomy Explainer).} 34 shared T0/T1 items aligned one-to-one with 34 T2 counterparts, plus 1 T2-specific addition (35 total) across Cam (12), Cut (6), VFX (6), and Sem (10 shared + 1 T2-specific).} \label{tab:case1_full} \\
\toprule
\textbf{Dimension} & \textbf{T0 / T1 Judge Checklist (Shared)} & \textbf{T2 Judge Checklist (1:1 Aligned + T2-Specific)} \\
\midrule
\endfirsthead
\multicolumn{3}{@{}l}{\textit{Table~\ref{tab:case1_full} (continued)}} \\
\toprule
\textbf{Dimension} & \textbf{T0 / T1 Judge Checklist (Shared)} & \textbf{T2 Judge Checklist (1:1 Aligned + T2-Specific)} \\
\midrule
\endhead
\midrule \multicolumn{3}{r@{}}{\textit{Continued on next page}} \\
\endfoot
\bottomrule
\endlastfoot
\textbf{Cam} & \textbf{A-01} \textit{Shot 1 left orbit, beam and phase labels} (0.0--6.4 s): The small Moon starts at upper left and moves steadily counterclockwise a little over one turn along the thin white orbit. The yellow-green beam extends downward around 2.35--2.65 s. As the Moon approaches the bottom, ``Full Moon'' appears below the orbit around 2.5--2.8 s. As it approaches the top between the Sun and Earth, ``New Moon'' appears above Earth around 5.3--5.6 s. & \textbf{A-01} \textit{Shot 1 left exomoon orbit, beam and phase labels} (0.0--6.4 s): The small warm rose-ivory exomoon starts at upper left and moves steadily counterclockwise a little over one turn along the thin bright-gold orbit (\#F2C94C). The cyan beam (\#38BDF8) extends downward around 2.35--2.65 s. ``Full Phase'' appears below the orbit around 2.5--2.8 s on approach to the bottom. ``Dark Phase'' appears above the turquoise planet around 5.3--5.6 s on approach to the top between the planet and the ice-cyan-white star. \\
\textbf{Cam} & \textbf{A-02} \textit{Shot 1 right-column large Moon real-time phase progression} (0.0--6.4 s): The large gray-white Moon on the right changes smoothly with the left orbit. A thin bright right rim widens to a lit right half, then a full disk near the bottom passage at about 2.7--2.8 s. Light contracts to the left half and then a sliver. The disk is nearly dark near the top passage at about 5.6--5.8 s, then a thin bright crescent returns on the right. & \textbf{A-02} \textit{Shot 1 right-column large rose-ivory exomoon real-time phase progression} (0.0--6.4 s): The large rose-ivory exomoon on the right changes smoothly with the left orbit. A thin bright right rim widens to a lit right half, then a full disk near the bottom passage at about 2.7--2.8 s. Light contracts to the left half and then a sliver. The disk is nearly dark near the top passage at about 5.6--5.8 s, then a thin bright crescent returns on the right. \\
\textbf{Cam} & \textbf{A-03} \textit{Shot 2 3D March wall calendar dolly-in focus} (7.4--9.7 s): After the 3D white March wall calendar sweeps into position on the right, the calendar smoothly enlarges and rotates toward a flatter tilted close-up focusing on its lower-left date cells (16, 17, 23, 24, 30, 31) with clear 3D perspective parallax; meanwhile, both left-side celestial bodies maintain stable sizes while drifting horizontally in opposite directions: the upper-left orange-red blood moon drifts steadily leftward and the lower-left total solar eclipse drifts steadily rightward toward the calendar's left edge, with both celestial disks remaining completely inside the frame. & \textbf{A-03} \textit{Shot 2 3D October star-gazing wall calendar dolly-in focus} (7.4--9.7 s): After the 3D warm parchment-colored October star-gazing wall calendar sweeps into position on the right, the calendar smoothly enlarges and rotates toward a flatter tilted close-up focusing on its key lower date cells (16, 17, 23, 24, 30, 31) with clear 3D perspective parallax; meanwhile, both left-side celestial bodies maintain stable sizes while drifting horizontally in opposite directions: the upper-left glowing magenta eclipsed moon (\#C026D3) drifts steadily leftward and the lower-left ice-cyan silver annular eclipse drifts steadily rightward toward the calendar's left edge, with both celestial disks remaining completely inside the frame. \\
\textbf{Cam} & \textbf{A-04} \textit{Shot 3 smooth pitch-down from overhead orbital view to edge-on view} (10.3--17.5 s): For roughly the first three seconds the white orbit looks nearly circular, with its upper and lower arcs outside the frame. The main change toward edge-on occurs around 13--15.5 s. The orbit flattens smoothly into a narrow ellipse, higher at screen left and lower at right against the horizontal brown umbra, and remains nearly edge-on through about 17 s. & \textbf{A-04} \textit{Shot 3 smooth pitch-down from overhead celadon star-track view to edge-on view} (10.3--17.5 s): For roughly the first three seconds the thin bright-gold orbit looks nearly circular, with its upper and lower arcs outside the frame. The main change toward edge-on occurs around 13--15.5 s. The orbit flattens smoothly into a narrow ellipse, higher at screen left and lower at right against the horizontal deep slate-blue umbra (\#1E2D3B), and remains nearly edge-on through about 17 s. \\
\textbf{Cam} & \textbf{A-05} \textit{Shot 3 edge-on lunar revolution and non-intersecting shadow passes} (17.0--23.2 s): In the tilted edge-on view, the small Moon continues revolving rapidly along the inclined white orbit; from approximately 17 to 23 s, its slender dark-gray shadow line clearly passes above or below Earth and its horizontal dark-brown umbral column at both left and right orbital extremes without intersecting them. & \textbf{A-05} \textit{Shot 3 edge-on exomoon revolution and non-intersecting shadow passes} (17.0--23.2 s): In the tilted edge-on view, the small exomoon continues revolving rapidly along the inclined bright-gold orbit; from approximately 17 to 23 s, its slender deep-slate shadow line clearly passes above or below the turquoise host planet and its horizontal deep slate-blue umbral column at both left and right orbital extremes without intersecting them. \\
\textbf{Cam} & \textbf{A-06} \textit{Shot 4 split-screen blood-moon slow push-in and space solar-eclipse occultation} (23.6--26.4 s): In the strictly equal-width left-right split screen, the left panel smoothly pushes in on the nighttime city buildings while the orange-red blood moon and starry sky drift steadily downward and leftward toward the building roofline; in the right panel above Earth's curved blue-and-white horizon from space, the dark lunar disk glides smoothly from upper right to lower left relative to the blazing Sun, aligning symmetrically over the Sun's center at approximately 25.5 s to form a bright total-eclipse coronal ring before continuing slightly past center to the lower left. & \textbf{A-06} \textit{Shot 4 split-screen observatory magenta-moon push-in and aurora-planet horizon exomoon occultation} (23.6--26.4 s): In the strictly equal-width left-right split screen, the left panel smoothly pushes in on the starry mountaintop observatory dome while the glowing magenta eclipsed moon and starry sky drift steadily downward and leftward toward the observatory silhouette; in the right panel above the curved horizon of the emerald-cyan aurora and icy-ocean host planet from space, the dark exomoon disk glides smoothly from upper right to lower left relative to the ice-cyan-white host star, aligning symmetrically over the host star's center at approximately 25.5 s to form a bright coronal ring before continuing slightly past center to the lower left. \\
\textbf{Cam} & \textbf{A-07} \textit{Shot 5 camera pitch-down, orbital node alignment, and lunar shadow striking Earth} (26.9--36.8 s): Returning to the light warm beige-gray orbital model, the camera lowers smoothly from a medium high angle to a near-edge-on tilted view (approximately 26.9--30.0 s); as the small Moon revolves rapidly, the inclined white orbit gradually opens and levels out horizontally into node alignment (approximately 32.0--36.2 s), so that at approximately 36.4--36.6 s, when the small Moon reaches the far-left orbital extreme, its slender dark-gray shadow line points straight rightward and strikes Earth's center. & \textbf{A-07} \textit{Shot 5 camera pitch-down, star-track node alignment, and exomoon shadow striking the host planet} (26.9--36.8 s): Returning to the celadon-gray laboratory orbital model, the camera lowers smoothly from a medium high angle to a near-edge-on tilted view (approximately 26.9--30.0 s); as the small exomoon revolves rapidly, the inclined bright-gold orbit gradually opens and levels out horizontally into node alignment (approximately 32.0--36.2 s), so that at approximately 36.4--36.6 s, when the small exomoon reaches the far-left orbital extreme, its slender deep-slate shadow line points straight rightward and strikes the turquoise host planet's center. \\
\textbf{Cam} & \textbf{A-08} \textit{Shot 5 lower-front shadow sweep, umbral entry, and pitch-up back to overhead view} (36.6--41.1 s): After the left-side alignment, the small Moon continues along the front-lower arc sweeping its slender shadow beneath Earth and the umbral column (approximately 36.7--37.6 s), then reaches the right orbital extreme and enters directly into Earth's horizontal umbral column (approximately 38.2--39.2 s); from approximately 39.2 to 41.1 s, the camera smoothly pitches steeply upward back to a high-angle near-overhead view of the large circular orbit, with Earth and the umbral column steady at the center. & \textbf{A-08} \textit{Shot 5 lower-front shadow sweep, umbral entry, and pitch-up back to overhead view} (36.6--41.1 s): After the left-side alignment, the small exomoon continues along the front-lower arc sweeping its slender shadow beneath the turquoise host planet and umbral column (approximately 36.7--37.6 s), then reaches the right orbital extreme and enters directly into the horizontal deep slate-blue umbral column (approximately 38.2--39.2 s); from approximately 39.2 to 41.1 s, the camera smoothly pitches steeply upward back to a high-angle near-overhead view of the large bright-gold circular orbit, with the host planet and deep slate-blue umbral column steady at the center. \\
\textbf{Cam} & \textbf{A-09} \textit{Shot 6 curved Earth umbra rightward sweep across Moon and ``Umbra'' reveal/fade-out} (42.0--47.3 s): The large centered gray-white Moon remains stationary while a massive curved pitch-black Earth umbra advances steadily at constant velocity from left to right, engulfing the illuminated surface (progressing from approximately 1/3 to 3/4 coverage); at approximately 44.0--44.2 s, italic ``Umbra'' wipes in from left to right inside the dark shadow region, holds until approximately 46.2 s, and fades out softly. & \textbf{A-09} \textit{Shot 6 curved host-planet umbra rightward sweep across exomoon and ``Core Shadow'' reveal/fade-out} (42.0--47.3 s): The large centered rose-ivory exomoon remains stationary while a massive curved pitch-black host-planet umbra advances steadily at constant velocity from left to right, engulfing the illuminated surface (progressing from approximately 1/3 to 3/4 coverage); at approximately 44.0--44.2 s, italic ``Core Shadow'' wipes in from left to right inside the dark shadow region, holds until approximately 46.2 s, and fades out softly. \\
\textbf{Cam} & \textbf{A-10} \textit{Shot 7 concentric-circle lunar eclipse overlapping-silhouette progression and sequential timestamps} (47.7--53.75 s): With the bright gray-white full moon at the right outer-ring edge (10:20) and the partially eclipsed moon at the right inner-ring edge (11:30) already fixed in place from the start of Shot 7, an active Moon emerges continuously downward and leftward from the 11:30 inner-ring edge into the inner umbral ring, transitioning into a coppery dark-red blood moon upon full umbral entry and leaving multiple overlapping coppery-red silhouettes as white timestamps 12:12 (approximately 49.5 s) and 12:46 (approximately 51.7 s) appear sequentially underneath. & \textbf{A-10} \textit{Shot 7 concentric-circle magenta-eclipse overlapping-silhouette progression and sequential timestamps} (47.7--53.75 s): With the rose-ivory full-phase exomoon at the right outer-ring edge (``20:10'') and the partially eclipsed exomoon at the right inner-ring edge (``21:20'') already fixed in place from the start of Shot 7, an active exomoon emerges continuously downward and leftward from the ``21:20'' inner-ring edge into the ``Core Shadow'' inner ring, transitioning into glowing magenta (\#C026D3) upon full umbral entry and leaving multiple overlapping magenta eclipsed-moon silhouettes as white timestamps ``22:02'' (approximately 49.5 s) and ``22:36'' (approximately 51.7 s) appear sequentially underneath. \\
\textbf{Cam} & \textbf{A-11} \textit{Shot 7 upper-left sunset rounded picture-in-picture horizontal expansion and solar descent} (50.9--53.75 s): At approximately 50.9 s, a narrow vertical rounded-rectangle picture-in-picture frame pops up in the upper-left corner and expands rapidly and smoothly horizontally over approximately 50.9--51.2 s into a wide rounded-rectangle window, inside which the setting sun amid orange-red clouds sinks continuously until half-submerged below the horizon through the end of the video. & \textbf{A-11} \textit{Shot 7 upper-left aurora star-setting rounded picture-in-picture horizontal expansion and host-star descent} (50.9--53.75 s): At approximately 50.9 s, a narrow vertical rounded-rectangle picture-in-picture frame with an ice-cyan glowing border pops up in the upper-left corner and expands rapidly and smoothly horizontally over approximately 50.9--51.2 s into a wide rounded-rectangle window, inside which the ice-cyan-white host star amid violet-cyan auroral clouds sinks continuously until half-submerged below the horizon through the end of the video. \\
\textbf{Cam} & \textbf{A-12} \textit{Compositional balance and shot-size pacing across all seven segments} (0.0--53.75 s): In order, show a balanced two-column phase diagram, two stacked disks left of a tilted March calendar, a centered orbit turning from overhead toward edge-on, equal side-by-side panels, and the centered orbit opening back toward overhead. Follow with a large centered Moon close-up and then horizontally centered concentric rings and a sunset inset at upper left. The common center may sit above mid-height. & \textbf{A-12} \textit{Compositional balance and shot-size pacing across all seven segments} (0.0--53.75 s): In order, show a balanced deep-plum two-column phase diagram, two stacked disks left of a tilted October calendar, a centered celadon orbital model turning from overhead toward edge-on, equal side-by-side panels, and the centered orbit opening back toward overhead. Follow with a large centered exomoon close-up and then horizontally centered concentric rings and a star-setting inset at upper left. The common center may sit above mid-height. \\
\midrule
\textbf{Cut} & \textbf{B-01} \textit{Junction from Shot 1 (deep-blue lunar phase two-column) to Shot 2 (black-background blood moon \& March calendar)} (6.4--7.4 s): From approximately 6.4--7.35 s, the 3D tilted white March wall calendar sweeps rapidly from the left edge of the frame to the right as a physical matte transition: the deep navy-blue lunar phase scene remains visible to the right of the calendar while the pure black blood moon and solar eclipse scene is simultaneously revealed behind its left edge, with no black-frame flicker. & \textbf{B-01} \textit{Junction from Shot 1 (deep plum-indigo phase two-column) to Shot 2 (void-indigo magenta eclipsed moon \& October calendar)} (6.4--7.4 s): From approximately 6.4--7.35 s, the 3D tilted warm parchment-colored October star-gazing wall calendar sweeps rapidly from the left edge of the frame to the right as a physical matte transition: the deep plum-indigo phase demonstration remains visible to the right of the calendar while the void-indigo obsidian-black scene with the glowing magenta eclipsed moon and ice-cyan silver annular eclipse is simultaneously revealed behind its left edge, with no black-frame flicker. \\
\textbf{Cut} & \textbf{B-02} \textit{Junction from Shot 2 (blood moon \& calendar) to Shot 3 (light beige-gray orbital inclination)} (9.7--10.3 s): From approximately 9.75--10.25 s, a horizontal left-to-right push-wipe transition occurs: the light warm beige-gray radial orbital diagram glides rightward from the left edge along a crisp vertical dividing line, pushing the pure-black blood moon and March calendar off the right edge of the frame. & \textbf{B-02} \textit{Junction from Shot 2 (magenta eclipsed moon \& October calendar) to Shot 3 (celadon-gray laboratory star-track inclination)} (9.7--10.3 s): From approximately 9.75--10.25 s, a horizontal left-to-right push-wipe transition occurs: the soft celadon-gray laboratory radial star-track diagram glides rightward from the left edge along a crisp vertical dividing line, pushing the void-indigo magenta eclipsed moon and October star-gazing calendar off the right edge of the frame. \\
\textbf{Cut} & \textbf{B-03} \textit{Junction from Shot 3 (tilted orbit) to Shot 4 (city blood moon $\times$ space solar eclipse split screen)} (23.1--23.7 s): From approximately 23.2--23.6 s, an opposing vertical dual-window slide-in transition enters over the light warm beige-gray edge-on orbital diagram: the left half-screen nighttime city blood-moon panel slides upward from the bottom edge while the right half-screen space Earth solar-eclipse panel slides synchronously downward from the top edge, locking flush into an equal-width split screen. & \textbf{B-03} \textit{Junction from Shot 3 (inclined bright-gold star-track) to Shot 4 (observatory magenta moon $\times$ aurora planet-horizon exomoon eclipse split screen)} (23.1--23.7 s): From approximately 23.2--23.6 s, an opposing vertical dual-window slide-in transition enters over the soft celadon-gray edge-on star-track diagram: the left half-screen mountaintop observatory magenta-moon panel slides upward from the bottom edge while the right half-screen emerald-cyan aurora planet-horizon exomoon-eclipse panel slides synchronously downward from the top edge, locking flush into an equal-width split screen. \\
\textbf{Cut} & \textbf{B-04} \textit{Junction from Shot 4 (split-screen live action) to Shot 5 (light beige-gray orbital node alignment)} (26.4--26.9 s): From approximately 26.45--26.85 s, a center-split bilateral horizontal push-open wipe occurs: the light warm beige-gray orbital model expands symmetrically outward from the vertical center axis, pushing the left nighttime blood-moon panel off the left edge and the right space Earth eclipse panel off the right edge. & \textbf{B-04} \textit{Junction from Shot 4 (split-screen observatory and space panels) to Shot 5 (celadon-gray laboratory star-track node alignment)} (26.4--26.9 s): From approximately 26.45--26.85 s, a center-split bilateral horizontal push-open wipe occurs: the soft celadon-gray laboratory star-track model expands symmetrically outward from the vertical center axis, pushing the left observatory magenta-moon panel off the left edge and the right aurora planet-horizon exomoon-eclipse panel off the right edge. \\
\textbf{Cut} & \textbf{B-05} \textit{Junction from Shot 5 (overhead orbital view) to Shot 6 (deep-blue starry lunar umbra close-up)} (41.1--42.1 s): From approximately 41.2--42.0 s, a soft cross-dissolve transition occurs: the light warm beige-gray overhead orbital diagram gradually fades out while the centered large Moon umbra close-up on the deep blue diagonal-stripe starfield fades in smoothly, showing a natural semi-transparent blend of Earth's umbral column and the large Moon mid-transition. & \textbf{B-05} \textit{Junction from Shot 5 (overhead celadon star-track) to Shot 6 (deep-plum starry exomoon umbra close-up)} (41.1--42.1 s): From approximately 41.2--42.0 s, a soft cross-dissolve transition occurs: the soft celadon-gray overhead star-track diagram gradually fades out while the centered large rose-ivory exomoon umbra close-up on the deep plum-indigo diagonal-stripe starfield fades in smoothly, showing a natural semi-transparent blend of the deep slate-blue umbral column and the large exomoon mid-transition. \\
\textbf{Cut} & \textbf{B-06} \textit{Junction from Shot 6 (lunar umbra close-up) to Shot 7 (concentric-circle eclipse progression)} (47.3--47.8 s): From approximately 47.3--47.7 s, a clean vertical upward push transition occurs: the deep-blue starry lunar umbra close-up pushes upward out of frame while the pure-black micro-star Umbra/Penumbra concentric-circle eclipse diagram pushes flush upward from below along a crisp horizontal boundary to fill the frame. & \textbf{B-06} \textit{Junction from Shot 6 (exomoon umbra close-up) to Shot 7 (concentric-circle magenta-moon eclipse progression)} (47.3--47.8 s): From approximately 47.3--47.7 s, a clean vertical upward push transition occurs: the deep plum-indigo starry exomoon umbra close-up pushes upward out of frame while the void-indigo micro-star ``Core Shadow'' / ``Outer Halo'' concentric-circle eclipse diagram pushes flush upward from below along a crisp horizontal boundary to fill the frame. \\
\midrule
\textbf{VFX} & \textbf{C-01} \textit{Shot 1 top solar glow and vertical yellow-green light beam axis} (0.0--6.4 s): A soft radial halo surrounds the warm-yellow Sun at the top of the left column. A translucent yellow-green shaft starts growing downward around 2.35 s and reaches the lower orbit by about 2.65 s. It is visible above and below Earth through the next alignment. & \textbf{C-01} \textit{Shot 1 top ice-cyan-white host-star glow and cyan vertical light axis} (0.0--6.4 s): A soft ice-cyan halo surrounds the ice-cyan-white host star (\#7DD3FC) at the top of the left column. A translucent cyan shaft (\#38BDF8) starts growing downward around 2.35 s and reaches the lower orbit by about 2.65 s. It is visible above and below the turquoise planet through the next alignment. \\
\textbf{VFX} & \textbf{C-02} \textit{Shot 2 lower-left total solar eclipse corona and diamond-ring optical flare} (7.4--9.7 s): Around the black eclipse disk in the lower left against pure black, a delicate golden-green coronal ring glows continuously while a bright warm-white diamond-ring optical flare bursts along its upper-right rim, progressively contracting from a large radiant bloom into a compact, sharp burst as the eclipse drifts rightward. & \textbf{C-02} \textit{Shot 2 lower-left cyan-silver annular eclipse corona and diamond-ring optical flare} (7.4--9.7 s): Around the dark eclipse disk in the lower left against the void-indigo background, a delicate ice-cyan silver coronal ring glows continuously while a bright ice-cyan-white diamond-ring optical flare (\#38BDF8) bursts along its upper-right rim, progressively contracting from a large radiant bloom into a compact, sharp burst as the eclipse drifts rightward. \\
\textbf{VFX} & \textbf{C-03} \textit{Shot 2 3D March wall calendar surface oblique light sweep} (6.8--9.7 s): As the 3D white wall calendar sweeps into frame and during the push-in, soft oblique lighting across the paper creates a smooth luminance gradient and diagonal sweeping shadow band, enhancing the calendar's volumetric spatial depth against black space. & \textbf{C-03} \textit{Shot 2 3D October star-gazing wall calendar surface oblique light sweep} (6.8--9.7 s): As the 3D warm parchment-colored October wall calendar sweeps into frame and during the push-in, soft oblique lighting across the paper creates a smooth luminance gradient and diagonal sweeping shadow band, enhancing the calendar's volumetric spatial depth against void-indigo space. \\
\textbf{VFX} & \textbf{C-04} \textit{Shot 4 right-panel space solar eclipse corona and vertical optical flare beam} (23.6--26.4 s): Above Earth's blue-and-white atmospheric horizon arc in the right half-screen, the blazing platinum-white Sun occulted by the dark Moon emits an intense ring-shaped coronal glow together with a vertical optical flare beam extending straight upward and downward (without horizontal cross rays), reaching symmetrical brilliance as the dark Moon aligns over the Sun at approximately 25.5 s. & \textbf{C-04} \textit{Shot 4 right-panel exomoon host-star eclipse ice-cyan corona and vertical optical flare beam} (23.6--26.4 s): Above the emerald-cyan aurora and icy-ocean host-planet horizon arc in the right half-screen, the blazing ice-cyan-white host star occulted by the dark exomoon emits an intense ring-shaped ice-cyan coronal glow together with a vertical optical flare beam (\#38BDF8) extending straight upward and downward (without horizontal cross rays), reaching symmetrical brilliance as the dark exomoon aligns over the host star at approximately 25.5 s. \\
\textbf{VFX} & \textbf{C-05} \textit{Shot 6 lunar curved umbra edge dark-red atmospheric refraction rim band} (42.0--47.3 s): As the pitch-black curved Earth umbra sweeps across the gray-white lunar surface, the curved terminator edge consistently displays a soft dark red-amber atmospheric-refraction transition glow rather than a harsh, unfeathered pure-black hard edge. & \textbf{C-05} \textit{Shot 6 exomoon curved umbra edge dark-magenta atmospheric refraction rim band} (42.0--47.3 s): As the pitch-black curved host-planet umbra sweeps across the rose-ivory exomoon surface, the curved terminator edge consistently displays a soft dark-magenta atmospheric-refraction transition glow (\#C026D3) rather than a harsh, unfeathered pure-black hard edge. \\
\textbf{VFX} & \textbf{C-06} \textit{Shot 7 upper-left sunset picture-in-picture glowing border and twilight cloud glow} (50.9--53.75 s): When the upper-left rounded picture-in-picture frame pops up at approximately 51.0 s, its outer border emits an intense bright-yellow glow that subsequently refines into a delicate bright-yellow glowing stroke as the window expands horizontally; inside the frame, orange-red clouds and the setting sun emit a warm scattered glow. & \textbf{C-06} \textit{Shot 7 upper-left aurora star-setting picture-in-picture ice-cyan glowing border and halo} (50.9--53.75 s): When the upper-left rounded picture-in-picture frame pops up at approximately 51.0 s, its outer border emits an intense ice-cyan glow (\#38BDF8) that subsequently refines into a delicate ice-cyan glowing stroke as the window expands horizontally; inside the frame, violet-cyan auroral clouds and the setting ice-cyan-white host star (\#7DD3FC) emit a soft scattered glow. \\
\midrule
\textbf{Sem} & \textbf{S1-01} \textit{Shot 1 lunar phase two-column subjects and English labels} (0.0--6.4 s): Over the deep navy-blue diagonal-stripe background, the left and right columns are clearly delineated: the left column displays the bright-yellow Sun at the top, centered Earth, thin white circular orbit, and orbiting small Moon; the right column displays the large cratered gray-white Moon; the English labels ``Lunar Phase'', ``Full Moon'', and ``New Moon'' are accurately positioned and spelled without error. & \textbf{S1-01} \textit{Shot 1 exomoon phase two-column subjects and English labels} (0.0--6.4 s): Over the deep plum-indigo observation background (\#1B1528), the left and right columns are clearly delineated: the left column displays the ice-cyan-white host star (\#7DD3FC) at the top, centered turquoise host planet (\#2A9D8F) with blue-green cloud bands, thin bright-gold circular orbit (\#F2C94C), and orbiting warm rose-ivory small exomoon; the right column displays the large cratered rose-ivory exomoon; the English labels ``Moon Phase'', ``Full Phase'', and ``Dark Phase'' are accurately positioned and spelled without error. \\
\textbf{Sem} & \textbf{S1-02} \textit{Shot 2 blood moon, solar eclipse, and tilted March wall calendar} (7.0--9.7 s): Against the pure black background, the left side displays the orange-red blood moon in the upper left above the golden-green total solar eclipse ring in the lower left; on the right sits the tilted white calendar with a cyan-blue top header displaying ``March'' (visible during the entry sweep around 7.1 s), clearly showing the 16th gray outline circle labeled ``Full Moon'', 17th ``St. Patrick's Day'', 24th single wireframe crescent-in-circle moon-phase icon (with the 23rd cell blank), and 30th solid dark-gray circular badge labeled ``New Moon''. & \textbf{S1-02} \textit{Shot 2 magenta eclipsed moon, cyan-silver annular eclipse, and tilted October star-gazing calendar} (7.0--9.7 s): Against the void-indigo obsidian-black background (\#0A0D18), the left side displays the glowing magenta eclipsed moon (\#C026D3) in the upper left above the ice-cyan silver annular eclipse in the lower left; on the right sits the tilted warm parchment-colored calendar (\#F5EFE6) with a deep-teal top header (\#0F766E) displaying centered white ``October'' (visible during the entry sweep around 7.1 s), clearly showing the 16th magenta circular badge ``Full Phase'', 17th magenta circular badge ``Autumn Equinox'', 23rd/24th wireframe moon-phase rings, and 30th deep slate-gray circular badge ``Dark Phase''. \\
\textbf{Sem} & \textbf{S1-03} \textit{Shot 3 and Shot 5 light beige-gray orbital umbra model} (10.3--23.2 s, 26.9--41.2 s): All core components of both orbital-mechanics segments are present: light warm beige-gray radial background (brighter on the left, darker on the right), centered Earth sphere, horizontal dark-brown umbral column extending rightward, thin pure-white circular orbital ring, and slender dark-gray shadow line trailing from the small Moon. & \textbf{S1-03} \textit{Shot 3 and Shot 5 celadon-gray laboratory orbital umbra model} (10.3--23.2 s, 26.9--41.2 s): Both orbital sequences have a soft celadon-gray radial background grading from pale pearl-celadon (\#DCE8E6) at the bright center (centered or left-biased per reference lighting) to slate-celadon (\#8FA9A6) toward the outer edges. A centered turquoise host planet (\#2A9D8F) casts a horizontal deep slate-blue umbra (\#1E2D3B) to screen right. A small exomoon on a thin bright-gold orbit (\#F2C94C) casts a finer deep-slate shadow line to screen right. \\
\textbf{Sem} & \textbf{S1-04} \textit{Shot 4 left-right split-screen live-action subjects} (23.6--26.4 s): The frame is strictly divided into equal-width left and right halves: the left panel depicts warm-lit high-rise city buildings beneath a deep warm starry sky with a prominent orange-red blood moon at upper right; the right panel depicts a space view overlooking Earth's blue-and-white cloud-covered curved horizon with a dark Moon occulting a blazing platinum-white Sun in the black sky above. & \textbf{S1-04} \textit{Shot 4 left-right split-screen observatory and space subjects} (23.6--26.4 s): The frame is strictly divided into equal-width left and right halves: the left panel depicts a glowing magenta eclipsed moon (\#C026D3) hovering above a silhouetted mountaintop observatory dome under a deep-plum starry sky; the right panel depicts a space view overlooking a host-planet curved horizon glowing with emerald-cyan auroras and icy-ocean cloud swirls, with a dark exomoon occulting the ice-cyan-white host star in the black sky above to form an ice-cyan coronal eclipse. \\
\textbf{Sem} & \textbf{S1-05} \textit{Shot 6 umbral close-up and Shot 7 concentric-circle progression elements} (42.0--53.75 s): Shot 6 shows a large centered gray-white Moon over a deep blue diagonal-stripe starry background with a pitch-black curved umbra and italic ``Umbra''; Shot 7 shows two thin gray-white concentric circles labeled ``Umbra'' and ``Penumbra'' over a pure black micro-star background, sequentially depicting overlapping lunar silhouettes transitioning from gray-white to coppery red, the four timestamps ``10:20'', ``11:30'', ``12:12'', and ``12:46'', and the upper-left rounded picture-in-picture of an orange-red sunset with clouds. & \textbf{S1-05} \textit{Shot 6 umbral close-up and Shot 7 concentric-circle progression elements} (42.0--53.75 s): Shot 6 shows a large centered rose-ivory exomoon over a deep plum-indigo diagonal-stripe micro-star field (\#1B1528) with a pitch-black curved umbra and white italic ``Core Shadow''; Shot 7 shows two thin silver-gray concentric circles labeled magenta-pink ``Core Shadow'' and light silver-gray ``Outer Halo'' over a void-indigo micro-star background (\#0A0D18), sequentially depicting overlapping exomoon silhouettes transitioning from rose-ivory to glowing magenta (\#C026D3), the four timestamps ``20:10'', ``21:20'', ``22:02'', and ``22:36'', and the upper-left ice-cyan-bordered rounded picture-in-picture of violet-cyan auroral clouds with a setting ice-cyan host star. \\
\textbf{Sem} & \textbf{S1-06} \textit{Per-scene color palettes and zero extraneous text across the entire video} (0.0--53.75 s): Scene-specific palettes are cleanly executed throughout (deep navy-blue lunar phase, pure-black blood moon and calendar, light warm beige-gray orbit, deep-blue starry umbra, pure-black concentric circles with coppery-red moon and orange-red sunset), and on-screen text contains only the specified English labels, calendar text, and timestamps, with no unrelated Chinese subtitles, garbled characters, or typos. & \textbf{S1-06} \textit{Per-scene target color palette and zero extraneous text across the entire video} (0.0--53.75 s): Follow the eight palette entries by role, including celadon backgrounds (\#DCE8E6 to \#8FA9A6), plum (\#1B1528), void indigo (\#0A0D18), slate blue (\#1E2D3B), gold (\#F2C94C), cyan (\#38BDF8), magenta (\#C026D3) and teal (\#0F766E). Include the specified turquoise planet, ice-cyan-white star, rose-ivory exomoon and parchment paper. Use only the specified replacement English labels, calendar text and times, with no unrelated subtitles, garbling or misspellings. \\
\textbf{Sem} & \textbf{S2-01} \textit{Cross-shot consistency of the orbital model between Shot 3 and Shot 5} (10.3--23.2 s and 26.9--41.2 s): Both light warm beige-gray orbital-mechanics segments maintain identical Earth sphere proportions, horizontal dark-brown umbral column thickness and placement, thin pure-white orbital stroke width, and radial background tone so viewers recognize them as a continuous demonstration of the same geometric model. & \textbf{S2-01} \textit{Cross-shot consistency of the celadon star-track model between Shot 3 and Shot 5} (10.3--23.2 s and 26.9--41.2 s): Both celadon-gray laboratory orbital-mechanics segments maintain identical turquoise host-planet proportions, horizontal deep slate-blue umbral column thickness and placement, thin bright-gold orbital stroke width, and celadon-gray radial background tone so viewers recognize them as a continuous demonstration of the same geometric model. \\
\textbf{Sem} & \textbf{S2-02} \textit{Cross-shot visual identity coherence of the Moon and blood moon across the entire video} (0.0--53.75 s): The lit Moon surfaces in Shots 1, 6 and 7 share gray-white crater and maria detail. Shot 6 shows a black shadow with a reddish amber rim. The disk entering the inner ring in Shot 7 turns copper red, visually consistent with the orange-red moons in Shot 2 and the left panel of Shot 4. & \textbf{S2-02} \textit{Cross-shot visual identity coherence of the exomoon and magenta eclipsed moon across the entire video} (0.0--53.75 s): The lit exomoon surfaces in Shots 1, 6 and 7 share rose-ivory cratered relief. Shot 6 shows a black shadow with a dark-magenta rim. The disk entering the inner ring in Shot 7 turns glowing magenta (\#C026D3), matching the moons in Shot 2 and the left observatory panel of Shot 4. Keep the host star and corona in the ice-cyan-white color family throughout. \\
\textbf{Sem} & \textbf{S3-01} \textit{Legibility of educational labels, calendar text, and timestamps across the entire video} (0.0--53.75 s): ``Lunar Phase'', ``Full Moon'', ``New Moon'', ``March'', ``St. Patrick's Day'', ``Umbra'', ``Penumbra'', and ``10:20'', ``11:30'', ``12:12'', ``12:46'' are all cleanly sized, high-contrast against their respective backgrounds, free of overlap or truncation, and held on screen long enough to be read comfortably. & \textbf{S3-01} \textit{Legibility of replacement educational labels, October calendar text, and timestamps across the entire video} (0.0--53.75 s): ``Moon Phase'', ``Full Phase'', ``Dark Phase'', ``October'', ``Autumn Equinox'', ``Core Shadow'', ``Outer Halo'', and ``20:10'', ``21:20'', ``22:02'', ``22:36'' are all cleanly sized, high-contrast against their respective backgrounds, free of overlap or truncation, and held on screen long enough to be read comfortably. \\
\textbf{Sem} & \textbf{S3-02} \textit{Multi-column layout safe margins and layer occlusion ordering} (0.0--53.75 s): Shot 1 has balanced columns with clear margins. Once both disks have emerged beside the March calendar in Shot 2, keep both disks fully visible during the date close-up. Flare rays may touch the page. In Shots 3 and 5 keep the narrow side-view ellipse in frame, allowing the opening orbit to extend beyond the top or bottom. In Shot 7 keep the upper-left sunset inset clear of the moon images, labels and four times. Ring arcs may pass behind it. & \textbf{S3-02} \textit{Multi-column layout safe margins and layer occlusion ordering} (0.0--53.75 s): Shot 1 has balanced deep-plum columns with clear margins. Once the October calendar wipe reveals the magenta moon and cyan-silver annular eclipse in Shot 2, keep both disks fully visible throughout the date close-up. Flare rays may touch the page. In Shots 3 and 5 keep the narrow gold side-view ellipse in frame, allowing the opening orbit to extend beyond the top or bottom. In Shot 7 keep the upper-left aurora inset clear of the magenta silhouettes, ``Core Shadow'', ``Outer Halo'' and all four times. Ring arcs may pass behind it. \\
\textbf{Sem} & \textit{(T2-specific check)} & \textbf{S1-D1} \textit{All segments, calendar header, and frame corners across the entire video} (0.0--53.75 s): Zero residual solar-system copy, institutional emblems, live-action scenes, or legacy colors from the reference video: no frame may retain ``Lunar Phase'', ``Full Moon'', ``New Moon'', ``March'', ``St. Patrick's Day'', ``Umbra'', ``Penumbra'', ``10:20'', ``11:30'', ``12:12'', ``12:46'', or the NASA logo/any institutional emblem, nor any residual light warm beige-brown backdrop, deep navy-blue or medium-blue starry backdrop, orange-red blood moon, coppery-red lunar eclipse, bright-yellow Sun, dark-brown umbral column, pure-white orbit, nighttime city skyline, or orange-red twilight sunset. \\
\end{longtable}}

\clearpage
\subsection{Case 2: Flat-Vector UI Showcase with Structured Assets}

\begin{center}
  \setfigcap
  \includegraphics[width=\textwidth]{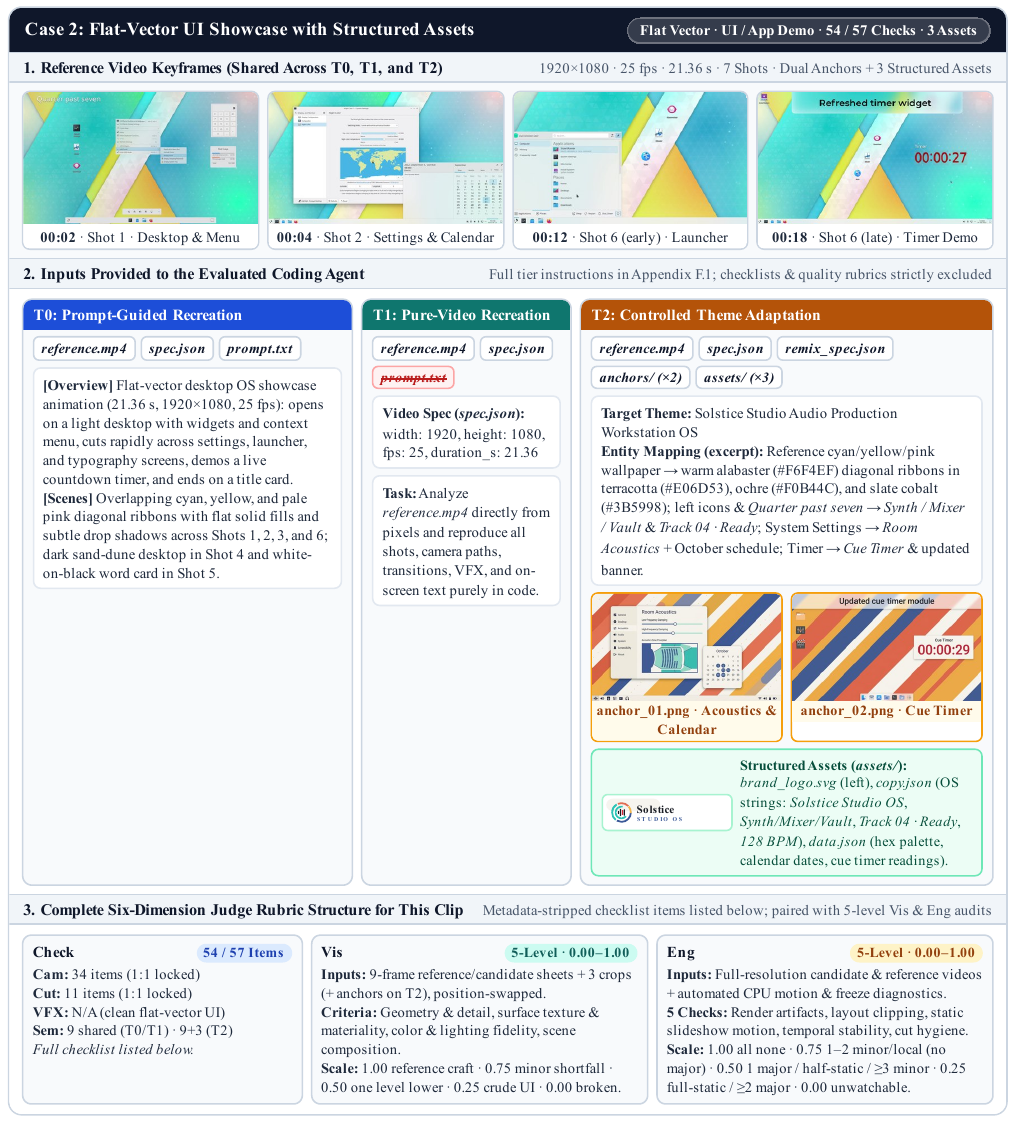}
  \caption{\textbf{Case 2 visual overview: Flat-Vector UI Showcase with Structured Assets.} Reference keyframes, exact T0/T1/T2 inputs provided to the coding agent (including dual visual anchors and structured \textit{assets/}: \textit{brand\_logo.svg}, \textit{copy.json}, and \textit{data.json}), and complete six-dimension evaluation rubric structure.}
  \label{fig:case2}
\end{center}

{\scriptsize
\setlength{\tabcolsep}{4pt}
\renewcommand{\arraystretch}{1.12}
\begin{longtable}{@{}>{\raggedright\arraybackslash}p{1.15cm}>{\raggedright\arraybackslash}p{7.08cm}>{\raggedright\arraybackslash}p{7.08cm}@{}}
\caption{\textbf{Complete metadata-stripped judge checklists for Case 2 (Flat-Vector UI Showcase).} 54 shared T0/T1 items aligned one-to-one with 54 T2 counterparts, plus 3 T2-specific additions (57 total) across Cam (34), Cut (11), and Sem (9 shared + 3 T2-specific).} \label{tab:case2_full} \\
\toprule
\textbf{Dimension} & \textbf{T0 / T1 Judge Checklist (Shared)} & \textbf{T2 Judge Checklist (1:1 Aligned + T2-Specific)} \\
\midrule
\endfirsthead
\multicolumn{3}{@{}l}{\textit{Table~\ref{tab:case2_full} (continued)}} \\
\toprule
\textbf{Dimension} & \textbf{T0 / T1 Judge Checklist (Shared)} & \textbf{T2 Judge Checklist (1:1 Aligned + T2-Specific)} \\
\midrule
\endhead
\midrule \multicolumn{3}{r@{}}{\textit{Continued on next page}} \\
\endfoot
\bottomrule
\endlastfoot
\textbf{Cam} & \textbf{A-01} \textit{All shots displaying desktop windows and panels} (Shots 1, 2, 3, 4, and 6): Windows, panels, and menus across every shot are uniformly flat-lit with zero specular hotspots or glossy reflections; in the light theme, rounded windows and opened menus carry crisp edges and subtle drop shadows to establish clear visual hierarchy. & \textbf{A-01} \textit{All shots displaying desktop windows and panels} (Shots 1, 2, 3, 4, and 6): Windows, panels, and menus across every shot are uniformly flat-lit with zero specular hotspots or glossy reflections; in the light theme, warm alabaster rounded windows and opened menus carry crisp edges and subtle drop shadows to establish clear visual hierarchy. \\
\textbf{Cam} & \textbf{A-02} \textit{Start of Shot 1} (desktop scale-in entrance and layout switch): The opening frame centers a scaled-down desktop rectangle surrounded by a blurred, enlarged border of the same wallpaper; the central desktop rectangle then expands symmetrically left and right until the blurred border disappears completely and the desktop fills the full screen. & \textbf{A-02} \textit{Start of Shot 1} (light audio desktop scale-in entrance and layout switch): The opening frame centers a scaled-down audio workstation desktop rectangle surrounded by a blurred, enlarged border of the same diagonal geometric-ribbon wallpaper; the central desktop rectangle then expands symmetrically left and right until the blurred border disappears completely and the desktop fills the full screen. \\
\textbf{Cam} & \textbf{A-03} \textit{Start of Shot 1} (during desktop expansion and settling): Frame 1's scaled-down desktop starts empty of icons, widgets, and bottom dock; as the rectangle expands to full screen and settles, three vertically stacked desktop icons on the left, right-side widgets, and the centered floating bottom dock panel emerge progressively from nothing. & \textbf{A-03} \textit{Shot 1 entrance through the last widget arrival}: Start with wallpaper alone in the inset. As it expands, Synth, Mixer and Vault grow in a vertical stack at screen left, DSP Load enters from screen right and the warm alabaster bottom bar (full-width taskbar or centered floating dock) rises from below. BPM Pad then descends into the upper right. \\
\textbf{Cam} & \textbf{A-04} \textit{Shot 1 after full-screen fill and before the layout switch}: The desktop menu and its attached submenu turn into view together from a narrow angled profile. The multi-row main panel settles near screen center with the submenu on its right. & \textbf{A-04} \textit{Shot 1 after full-screen fill and before the layout switch}: The audio-routing menu and its attached submenu turn into view together from a narrow angled profile. The multi-row main panel settles near screen center with the submenu on its right. \\
\textbf{Cam} & \textbf{A-05} \textit{Mid-to-late Shot 1} (transition between the two desktop layouts): The switch between the two desktop layouts uses a semi-transparent cross-fade overlap: intermediate frames visibly superimpose both sets of windows and widgets rather than cutting instantaneously in a single frame. & \textbf{A-05} \textit{Mid-to-late Shot 1} (transition between the two desktop layouts): The switch between the two desktop layouts uses a semi-transparent cross-fade overlap: intermediate frames visibly superimpose both sets of audio windows and widgets rather than cutting instantaneously in a single frame. \\
\textbf{Cam} & \textbf{A-06} \textit{Shot 1 after the layout switch completes}: The second layout presents a clear three-zone composition: a file manager window occupies the center-left, a media player widget floats in the upper right, and a compact vertical application category menu panel sits in the lower right. & \textbf{A-06} \textit{Shot 1 after the layout switch completes}: The second layout presents a clear three-zone composition: the ``Sample Browser'' window occupies the center-left, the crimson ``Studio Deck'' mini player widget floats in the upper right, and a vertical column of ``Preset Banks'' favorites lines the lower-right edge. \\
\textbf{Cam} & \textbf{A-07} \textit{Shot 1 before and after the layout switch} (upper-left clock text): In sync with the desktop layout switch, the thin upper-left text updates from the phrase ``Quarter past seven'' to digital time ``19:24'' with date ``2022. 09. 23.'' underneath, completely replacing the original phrase. & \textbf{A-07} \textit{Shot 1 before and after the layout switch} (upper-left status text): In sync with the desktop layout switch, the thin upper-left text updates from ``Track 04 $\cdot$ Ready'' to ``128 BPM'' with ``SESSION 09.23'' underneath, completely replacing the original status phrase. \\
\textbf{Cam} & \textbf{A-08} \textit{Second layout of Shot 1} (inside the file manager window): Inside the second layout's file manager window, a multi-row context menu is displayed open beside a file icon with a secondary submenu cascading tightly to its right, held cleanly through the end of Shot 1. & \textbf{A-08} \textit{Second layout of Shot 1} (inside the Sample Browser window): Inside the second layout's ``Sample Browser'' window, a multi-row context menu is displayed open beside an audio stem icon with a secondary submenu cascading tightly to its right, held cleanly through the end of Shot 1. \\
\textbf{Cam} & \textbf{A-09} \textit{Entire Shot 1} (desktop scale-in and dual-layout switch): Shot 1 lasts approximately 4.0 s (anything between 3.5 and 4.5 s passes). & \textbf{A-09} \textit{Entire Shot 1} (audio desktop scale-in and dual-layout switch): Shot 1 lasts approximately 4.0 s (anything between 3.5 and 4.5 s passes). \\
\textbf{Cam} & \textbf{A-10} \textit{Entire Shot 2} (System Settings and calendar widget): The white System Settings window occupies the main center-left area while the calendar widget sits in the lower right with its upper-left corner overlapping atop the settings window's lower-right corner. & \textbf{A-10} \textit{Entire Shot 2} (Room Acoustics settings and October calendar widget): The warm alabaster ``Room Acoustics'' settings window occupies the main center-left area while the ``October'' studio calendar widget sits in the lower right with its upper-left corner overlapping atop the settings window's lower-right corner. \\
\textbf{Cam} & \textbf{A-11} \textit{Entire Shot 2} (System Settings and calendar widget): Shot 2 lasts approximately 0.75 s (anything between 0.5 and 1.0 s passes). & \textbf{A-11} \textit{Entire Shot 2} (Room Acoustics settings and October calendar widget): Shot 2 lasts approximately 0.75 s (anything between 0.5 and 1.0 s passes). \\
\textbf{Cam} & \textbf{A-12} \textit{Entire Shot 3} (two white windows and lower-left launcher): Hold two light windows side by side, Filelight at upper left and Display Configuration at right. An already open launcher at lower left covers the lower edge of Filelight. One context menu overlaps the launcher's right edge. & \textbf{A-12} \textit{Entire Shot 3} (Spectrum and Audio Routing windows plus lower-left launcher): Hold the alabaster Spectrum window at upper left beside Audio Routing on the right. The already open Studio Launcher at lower left covers the lower edge of Spectrum. Its context menu extends past the launcher's right edge. \\
\textbf{Cam} & \textbf{A-13} \textit{Entire Shot 3} (two white windows and lower-left launcher): Shot 3 lasts approximately 0.75 s (anything between 0.5 and 1.0 s passes). & \textbf{A-13} \textit{Entire Shot 3} (two warm alabaster windows and lower-left Studio Launcher): Shot 3 lasts approximately 0.75 s (anything between 0.5 and 1.0 s passes). \\
\textbf{Cam} & \textbf{A-14} \textit{Entire Shot 4} (dark-theme sand-dune desktop): The dark file manager sits lower and farther right than the dark terminal, overlapping the terminal's right portion and part of the large white wallpaper numerals at lower right. & \textbf{A-14} \textit{Entire Shot 4} (dark recording-studio theme desktop): The charcoal ``Master Vault'' project manager window sits lower and farther right than the charcoal ``DSP Console'' terminal window, overlapping the terminal's right portion and part of the large warm-alabaster project-code lettering (solid or semi-transparent) at lower right. \\
\textbf{Cam} & \textbf{A-15} \textit{Entire Shot 4} (dark-theme sand-dune desktop): Shot 4 lasts approximately 0.75 s (anything between 0.5 and 1.0 s passes). & \textbf{A-15} \textit{Entire Shot 4} (dark recording-studio theme desktop): Shot 4 lasts approximately 0.75 s (anything between 0.5 and 1.0 s passes). \\
\textbf{Cam} & \textbf{A-16} \textit{Entire Shot 5} (white-on-black word card): Only one white word or phrase appears at center frame at a time, cycling cleanly in order (``Widgets'' $\to$ ``are'' $\to$ ``resizable'' $\to$ ``and'' $\to$ ``more accessible.''), with each prior word removed before the next appears. & \textbf{A-16} \textit{Entire Shot 5} (warm alabaster word card on charcoal-black): Only one warm alabaster word or phrase appears at center frame at a time, cycling cleanly in order (``Modules'' $\to$ ``are'' $\to$ ``scalable'' $\to$ ``and'' $\to$ ``stage ready.''), with each prior word removed before the next appears. \\
\textbf{Cam} & \textbf{A-17} \textit{Entire Shot 5} (white-on-black word card): All five sequential white words/phrases stay strictly centered horizontally and vertically along the frame center axes without drift or skew. & \textbf{A-17} \textit{Entire Shot 5} (warm alabaster word card on charcoal-black): All five sequential warm alabaster words/phrases stay strictly centered horizontally and vertically along the frame center axes without drift or skew. \\
\textbf{Cam} & \textbf{A-18} \textit{Shot 5 when ``resizable'' appears}: As soon as ``resizable'' appears, a thin solid white rectangular selection box encloses it with a solid white circular handle at each of the four corners. & \textbf{A-18} \textit{Shot 5 when ``scalable'' appears}: As soon as ``scalable'' appears, a thin solid warm alabaster rectangular selection box encloses it with a solid warm alabaster circular handle at each of the four corners. \\
\textbf{Cam} & \textbf{A-19} \textit{Mid-to-late Shot 5} (selection-box expansion phase): The white selection box grows outward from a compact rectangle around ``resizable'' to a much wider and taller one around ``more accessible.'' before fading. & \textbf{A-19} \textit{Mid-to-late Shot 5} (selection-box expansion phase): The warm alabaster selection box grows outward from a compact rectangle around ``scalable'' to a much wider and taller one around ``stage ready.'' before fading. \\
\textbf{Cam} & \textbf{A-20} \textit{Second half of Shot 5} (selection-box border transformation): As the white rectangle grows, its solid edges give way to evenly spaced round dots, with larger filled disks at all four corners. & \textbf{A-20} \textit{Second half of Shot 5} (selection-box border transformation): As the warm alabaster rectangle grows, its solid edges give way to evenly spaced round dots, with larger filled disks at all four corners. \\
\textbf{Cam} & \textbf{A-21} \textit{Final stretch of Shot 5 before the cross-dissolve}: Staged fade-out occurs at the end of Shot 5: the white dotted selection box fades out frame by frame until gone while the text ``more accessible.'' remains at full brightness; the text fades only during the subsequent cross-dissolve into Shot 6. & \textbf{A-21} \textit{Final stretch of Shot 5 before the cross-dissolve}: Staged fade-out occurs at the end of Shot 5: the warm alabaster dotted selection box fades out frame by frame until gone while the text ``stage ready.'' remains at full brightness; the text fades only during the subsequent cross-dissolve into Shot 6. \\
\textbf{Cam} & \textbf{A-22} \textit{Entire Shot 5} (white-on-black word card): Shot 5 lasts approximately 3.5 s (anything between 3.0 and 4.0 s passes). & \textbf{A-22} \textit{Entire Shot 5} (warm alabaster word card on charcoal-black): Shot 5 lasts approximately 3.5 s (anything between 3.0 and 4.0 s passes). \\
\textbf{Cam} & \textbf{A-23} \textit{Start of Shot 6 (light desktop widget demo) before calendar exit}: The calendar widget on the right side of the desktop visibly enlarges upward and leftward from its lower-right corner, growing markedly in both width and height as its top-left edge and visual center shift upward and leftward. & \textbf{A-23} \textit{Start of Shot 6 (light audio desktop widget demo) before calendar exit}: The ``October'' schedule calendar widget on the right side of the desktop visibly enlarges upward and leftward from its lower-right corner, growing markedly in both width and height as its top-left edge and visual center shift upward and leftward. \\
\textbf{Cam} & \textbf{A-24} \textit{Shot 6 transition from calendar to application launcher}: The lower-left application launcher fades in concurrently as the right-side calendar fades out, producing semi-transparent overlap frames showing both widgets together rather than an abrupt single-frame swap. & \textbf{A-24} \textit{Shot 6 transition from calendar to Studio Launcher}: The lower-left two-column ``Studio Launcher'' fades in concurrently as the right-side ``October'' calendar fades out, producing semi-transparent overlap frames showing both widgets together rather than an abrupt single-frame swap. \\
\textbf{Cam} & \textbf{A-25} \textit{Mid Shot 6} (lower-left zoom-in and cross-dissolve back to full-screen desktop): The entire screen zooms smoothly in to roughly 1.5$\times$ anchored on the lower-left corner (enlarging the launcher, diagonal wallpaper bands, and desktop icons while pushing the upper-left desktop icon off-screen), and then returns to original 1.0$\times$ full-screen scale via a smooth semi-transparent cross-dissolve into the unzoomed desktop rather than zooming back out. & \textbf{A-25} \textit{Mid Shot 6} (lower-left zoom-in and cross-dissolve back to full-screen desktop): The entire screen zooms smoothly in to roughly 1.5$\times$ anchored on the lower-left corner (enlarging the Studio Launcher, diagonal ribbon wallpaper, and desktop icons while pushing the upper-left desktop icon off-screen), and then returns to original 1.0$\times$ full-screen scale via a smooth semi-transparent cross-dissolve into the unzoomed desktop rather than zooming back out. \\
\textbf{Cam} & \textbf{A-26} \textit{Mid Shot 6} (timer appearance during cross-dissolve back to unzoomed desktop): During the cross-dissolve back to the unzoomed desktop, a timer widget emerges on the right with large dark numerals ``00:00:04'' beneath small ``Timer'' text fading smoothly from faint to solid, while a multi-row preset menu opens along the right edge of the numerals and settles opaque as the dissolve completes. & \textbf{A-26} \textit{Mid Shot 6} (Cue Timer appearance during cross-dissolve back to unzoomed desktop): During the cross-dissolve back to the unzoomed desktop, a ``Cue Timer'' countdown widget emerges on the right with large dark numerals ``00:00:04'' beneath small ``Cue Timer'' text fading smoothly from faint to solid, while a multi-row options menu opens along the right edge of the numerals and settles opaque as the dissolve completes. \\
\textbf{Cam} & \textbf{A-27} \textit{Late Shot 6} (timer reset to red ``00:00:30''): The menu disappears as the timer resets to deep-red ``00:00:30'', uncovering the full readout. & \textbf{A-27} \textit{Late Shot 6} (Cue Timer reset to crimson ``00:00:30''): When Cue Timer changes to crimson ``00:00:30'', the menu disappears and the full readout is visible on either the wallpaper or an alabaster card. \\
\textbf{Cam} & \textbf{A-28} \textit{Second half of Shot 6} (top frosted banner emergence): A wide translucent frosted light banner slides downward from the top edge of the frame into a centered header bar, subtly revealing the blurred diagonal wallpaper color bands underneath. & \textbf{A-28} \textit{Second half of Shot 6} (top frosted banner emergence): A wide translucent frosted warm alabaster banner slides downward from the top edge of the frame into a centered header bar, subtly revealing the blurred diagonal geometric-ribbon wallpaper underneath. \\
\textbf{Cam} & \textbf{A-29} \textit{Second half of Shot 6} (top banner typewriter animation): Centered black text in the frosted top banner builds one character at a time until it reads ``Refreshed timer widget''. & \textbf{A-29} \textit{Second half of Shot 6} (top banner typewriter animation): Centered charcoal text in the frosted top banner builds one character at a time until it reads ``Updated cue timer module''. \\
\textbf{Cam} & \textbf{A-30} \textit{Second half through end of Shot 6} (timer countdown synced with typing): The deep red countdown advances from ``00:00:30'' to ``00:00:25'' in one-unit steps (about 0.8 s apart in the reference). It shows ``00:00:28'' as the banner text finishes and ``00:00:25'' just before the cut. & \textbf{A-30} \textit{Second half through end of Shot 6} (Cue Timer countdown synced with typing): The crimson countdown advances from ``00:00:30'' to ``00:00:25'' in one-unit steps (about 0.8 s apart in the reference). It shows ``00:00:28'' as the banner text finishes and ``00:00:25'' just before the cut. \\
\textbf{Cam} & \textbf{A-31} \textit{Entire Shot 6} (light desktop widgets and timer demo): Shot 6 lasts approximately 9.5 s (anything between 8.0 and 11.0 s passes). & \textbf{A-31} \textit{Entire Shot 6} (light audio desktop widgets and Cue Timer demo): Shot 6 lasts approximately 9.5 s (anything between 8.0 and 11.0 s passes). \\
\textbf{Cam} & \textbf{A-32} \textit{Entire Shot 7} (blurred backdrop with centered black title card): The single centered line of black sans-serif text stays locked at identical coordinates and font size across the start, middle, and end of the shot with zero scaling, drift, or jitter. & \textbf{A-32} \textit{Entire Shot 7} (blurred warm backdrop with centered charcoal-black tagline): The single centered line of charcoal-black sans-serif text stays locked at identical coordinates and font size across the start, middle, and end of the shot with zero scaling, drift, or jitter. \\
\textbf{Cam} & \textbf{A-33} \textit{Entire Shot 7} (blurred backdrop with centered black title card): Behind the static black text, the blurred wallpaper backdrop drifts slowly and continuously: bright light-yellow and white patches starting in the lower right glide smoothly toward the upper left by shot end. & \textbf{A-33} \textit{Entire Shot 7} (blurred warm backdrop with centered charcoal-black tagline): Behind the static charcoal-black text, the blurred warm wallpaper backdrop drifts slowly and continuously: ochre-amber and warm-alabaster bright bands starting in the lower right glide smoothly toward the upper left by shot end. \\
\textbf{Cam} & \textbf{A-34} \textit{Entire Shot 7} (blurred backdrop with centered black title card): Shot 7 lasts approximately 2.0 s (anything between 1.5 and 2.5 s passes). & \textbf{A-34} \textit{Entire Shot 7} (blurred warm backdrop with centered charcoal-black tagline): Shot 7 lasts approximately 2.0 s (anything between 1.5 and 2.5 s passes). \\
\midrule
\textbf{Cut} & \textbf{B-01} \textit{Junction between Shot 1 (dual-layout desktop with file manager menu) and Shot 2} (System Settings with calendar): Clean hard cut: the preceding frame still displays the desktop with the file manager and two-tier context menu, and the very next frame switches instantaneously to the white System Settings window and calendar with zero transition frames. & \textbf{B-01} \textit{Junction between Shot 1 (dual-layout desktop with Sample Browser menu) and Shot 2} (Room Acoustics with October calendar): Clean hard cut: the preceding frame still displays the desktop with Sample Browser and its two-tier context menu, and the very next frame switches instantaneously to the warm alabaster Room Acoustics settings window and October calendar with zero transition frames. \\
\textbf{Cut} & \textbf{B-02} \textit{Hard cut junction between Shot 1 and Shot 2}: No frame overlaps both screens semi-transparently, and no fade-out or fade-in luminance ramp occurs. & \textbf{B-02} \textit{Hard cut junction between Shot 1 and Shot 2}: No frame overlaps both screens semi-transparently, and no fade-out or fade-in luminance ramp occurs. \\
\textbf{Cut} & \textbf{B-03} \textit{Junction between Shot 2 (System Settings with calendar) and Shot 3} (two white windows plus lower-left launcher): Clean hard cut: the preceding frame still shows System Settings and the calendar, and the very next frame switches instantaneously to the two white windows and lower-left launcher with zero transition frames. & \textbf{B-03} \textit{Junction between Shot 2 (Room Acoustics with October calendar) and Shot 3} (Spectrum / Audio Routing windows plus lower-left launcher): Clean hard cut: the preceding frame still shows Room Acoustics and the calendar, and the very next frame switches instantaneously to the two warm alabaster audio windows and lower-left Studio Launcher with zero transition frames. \\
\textbf{Cut} & \textbf{B-04} \textit{Hard cut junction between Shot 2 and Shot 3}: No semi-transparent cross-dissolve frames, fades, or wipes appear between the two screens. & \textbf{B-04} \textit{Hard cut junction between Shot 2 and Shot 3}: No semi-transparent cross-dissolve frames, fades, or wipes appear between the two screens. \\
\textbf{Cut} & \textbf{B-05} \textit{Junction between Shot 3 (light dual windows and launcher) and Shot 4} (dark-theme sand-dune desktop): Clean hard cut: the preceding frame shows the bright light-theme desktop with two windows, and the very next frame switches instantaneously to the dark-theme sand-dune desktop with no transition frames or dark buffer. & \textbf{B-05} \textit{Junction between Shot 3 (light dual windows and launcher) and Shot 4} (dark recording-studio desktop): Clean hard cut: the preceding frame shows the bright light-theme audio desktop with two windows, and the very next frame switches instantaneously to the dark slate-navy and charcoal recording-studio desktop with no transition frames or dark buffer. \\
\textbf{Cut} & \textbf{B-06} \textit{Junction between Shot 4 (dark-theme sand-dune desktop) and Shot 5} (white-on-black word card): Clean hard cut: the preceding frame shows the dark sand-dune desktop with terminal and file manager windows, and the very next frame switches instantaneously to the pure-black white-text word card with zero transition frames. & \textbf{B-06} \textit{Junction between Shot 4 (dark recording-studio desktop) and Shot 5} (warm alabaster word card on charcoal-black): Clean hard cut: the preceding frame shows the dark studio desktop with DSP Console and Master Vault windows, and the very next frame switches instantaneously to the charcoal-black warm-alabaster word card with zero transition frames. \\
\textbf{Cut} & \textbf{B-07} \textit{Hard cut junction between Shot 4 and Shot 5}: No desktop fade-to-black, empty black hold frame, or text fade-in occurs; the dark desktop disappears and Shot 5's opening word appears on the exact same adjacent-frame cut. & \textbf{B-07} \textit{Hard cut junction between Shot 4 and Shot 5}: No desktop fade-to-black, empty black hold frame, or text fade-in occurs; the dark workstation disappears and Shot 5's opening word ``Modules'' appears on the exact same adjacent-frame cut. \\
\textbf{Cut} & \textbf{B-08} \textit{Junction between Shot 5 (white-on-black word card) and Shot 6} (light desktop calendar and timer demo): Cross-dissolve transition: multiple intermediate frames visibly superimpose the white-on-black phrase and the light diagonal-ribbon desktop semi-transparently rather than cutting in one frame. & \textbf{B-08} \textit{Junction between Shot 5 (warm alabaster word card on charcoal-black) and Shot 6} (light audio desktop calendar and Cue Timer demo): Cross-dissolve transition: multiple intermediate frames visibly superimpose the ``stage ready.'' phrase over charcoal-black with the light terracotta/ochre/cobalt diagonal-ribbon desktop semi-transparently rather than cutting in one frame. \\
\textbf{Cut} & \textbf{B-09} \textit{Cross-dissolve junction between Shot 5 and Shot 6}: The two images visibly overlap for a brief fraction of a second, about 0.2 s in the reference and clearly under one second. & \textbf{B-09} \textit{Cross-dissolve junction between Shot 5 and Shot 6}: The two images visibly overlap for a brief fraction of a second, about 0.2 s in the reference and clearly under one second. \\
\textbf{Cut} & \textbf{B-10} \textit{Cross-dissolve junction between Shot 5 and Shot 6}: No completely empty pure-black frame occurs anywhere during the dissolve; the white-on-black text blends directly into the brightening light desktop. & \textbf{B-10} \textit{Cross-dissolve junction between Shot 5 and Shot 6}: No completely empty pure-black frame occurs anywhere during the dissolve; the charcoal-black word card blends directly into the brightening light audio desktop. \\
\textbf{Cut} & \textbf{B-11} \textit{Junction between Shot 6 (light desktop timer and top banner) and Shot 7} (blurred backdrop with centered black text): Clean hard cut: the preceding frame shows the light desktop with timer and top frosted banner, and the very next frame switches instantaneously to the blurred backdrop with centered black text with zero transition frames. & \textbf{B-11} \textit{Junction between Shot 6 (light audio desktop Cue Timer and top banner) and Shot 7} (blurred warm backdrop with centered charcoal-black tagline): Clean hard cut: the preceding frame shows the light desktop with Cue Timer and top frosted banner, and the very next frame switches instantaneously to the blurred warm backdrop with centered charcoal-black tagline with zero transition frames. \\
\midrule
\textbf{Sem} & \textbf{S1-01} \textit{Shots 1, 2, 3, and 6} (light-theme desktop shots): Shots 1, 2, 3 and 6 share cyan, yellow and pale pink diagonal ribbons with fine white speckles and pale rounded windows or panels. Shot 1 first shows a short centered bottom dock with a small tray above it, then a top bar and a left vertical panel. At normal scale, Shots 2, 3 and 6 show a full-width light bottom bar with launcher at left and tray at right. & \textbf{S1-01} \textit{Shots 1, 2, 3, and 6} (light-theme audio desktop shots): Shots 1, 2, 3 and 6 share warm alabaster (\#F6F4EF) wallpaper pieced with diagonal geometric ribbons in terracotta coral (\#E06D53), ochre amber (\#F0B44C) and slate cobalt (\#3B5998) sprinkled with fine gold dots, along with warm alabaster rounded window and panel cards. At normal scale, settled Shots 2, 3 and 6 show a full-width warm alabaster (\#F6F4EF) bottom taskbar with audio launcher and core synth icons at screen left and status tray at screen right; Shot 1 may use either that unified full-width bottom taskbar or mirror the reference panel switch (short centered bottom dock with a small tray above it, then a top bar and left vertical panel), allowing entrance and zoom to alter visible bounds. \\
\textbf{Sem} & \textbf{S1-02} \textit{Entire Shot 1} (dual-layout desktop showcase): Shot 1's first layout includes three vertically stacked desktop icons on the left, thin upper-left text ``Quarter past seven'', calculator and disk-usage widgets on the right, and a two-tier center-right context menu; the second layout switches to upper-left ``19:24'' with date ``2022. 09. 23.'', a center-left file manager window (with a two-tier file context menu), an upper-right red-cover media player widget, and a lower-right application category menu panel. & \textbf{S1-02} \textit{Entire Shot 1} (dual-layout audio desktop showcase): Shot 1's first layout includes three vertically stacked audio workstation icons on the left (Synth, Mixer, Vault), thin light upper-left text ``Track 04 $\cdot$ Ready'', right-side BPM Pad and DSP Load Meter widgets, and a two-tier center-right audio-routing context menu; the second layout switches to upper-left ``128 BPM'' with ``SESSION 09.23'' below, center-left ``Sample Browser'' window (with multicolored audio stem icons and two-tier context menu), upper-right crimson (\#D62839) ``Studio Deck'' mini player widget, and right-side ``Preset Banks'' favorites list. \\
\textbf{Sem} & \textbf{S1-03} \textit{Shot 2 (System Settings) and Shot 3} (dual windows plus launcher): Shot 2 shows a white ``Night Color'' settings window on the left with a blue world map and two temperature sliders. The lower-right ``September'' calendar has weekday headers and two light-blue date cells. Shot 3 shows ``Filelight'' on the left with a green and gray ring and three blue folder buttons side by side, ``Display Configuration'' on the right with resolution, scale and refresh-rate controls, and a lower-left launcher with an avatar, search field and one context menu. & \textbf{S1-03} \textit{Shot 2 (Room Acoustics settings) and Shot 3} (dual audio windows plus launcher): In Shot 2 the left alabaster ``Room Acoustics'' window shows a cobalt and mint-teal concert-hall plan and two damping sliders. The lower-right ``October'' calendar shows weekdays and cobalt date highlights. In Shot 3 the left ``Spectrum'' window shows a concentric emblem with a multicolored outer ring and mint-teal inner arc above three cobalt buttons labeled ``Scan Stems'', ``Scan Library'' and ``Scan Drive''. The right ``Audio Routing'' window shows ``Sample Rate'', ``Buffer Size'', ``Latency'' and ``Output''. The lower-left ``Studio Launcher'' includes an avatar, search box and context menu. \\
\textbf{Sem} & \textbf{S1-04} \textit{Shot 4 (dark-theme desktop) and Shot 5} (white-on-black word card): Shot 4 uses the beige sand-dune wallpaper accented with teal geometric blocks and a small red crab (with large white numerals in the lower right), overlaid with a dark terminal window displaying green-and-cyan monospaced text on the left and a dark file manager displaying four blue folders above a grid of file icons on the right; Shot 5 presents centered white text on pure black cycling ``Widgets'', ``are'', ``resizable'', ``and'', ``more accessible.'' with the white solid-to-dotted selection box. & \textbf{S1-04} \textit{Shot 4 (dark recording-studio desktop) and Shot 5} (warm alabaster word card on charcoal-black): Shot 4 uses the deep slate-navy (\#23293A) geometric ridge acoustic-wave wallpaper (with large warm-alabaster project-code lettering, solid or semi-transparent, in the lower right), overlaid with the charcoal (\#1B1E26) ``DSP Console'' terminal displaying mint-teal (\#2EC4B6) monospaced audio logs on the left and the charcoal ``Master Vault'' project manager displaying four mint-teal folders with stem files below on the right; Shot 5 presents centered warm alabaster (\#F6F4EF) sans-serif text on solid charcoal-black (\#1B1E26) cycling ``Modules'', ``are'', ``scalable'', ``and'', ``stage ready.'' with the warm alabaster solid-to-dotted selection box. \\
\textbf{Sem} & \textbf{S1-05} \textit{Shot 6 (widget interaction demo) and Shot 7} (blurred backdrop closing card): Shot 6 displays the ``September'' calendar card on the light desktop, lower-left two-column light application launcher, right-side timer widget with ``Timer'' header and deep-red countdown numerals (``00:00:30'' down to ``00:00:25''), and the top frosted banner spelling ``Refreshed timer widget'' in black; Shot 7 displays heavily blurred cyan, yellow, and white backdrop washes behind the centered single-line black sans-serif sentence ``View the currently playing song in your panel.'' & \textbf{S1-05} \textit{Shot 6 (Cue Timer interaction demo) and Shot 7} (blurred warm-backdrop closing card): Shot 6 displays the ``October'' schedule calendar card on the light desktop, lower-left two-column warm alabaster ``Studio Launcher'', right-side countdown widget with ``Cue Timer'' header and crimson (\#D62839) countdown numerals (``00:00:30'' down to ``00:00:25''), and the top translucent warm alabaster frosted banner spelling ``Updated cue timer module'' in charcoal-black; Shot 7 displays heavily blurred terracotta, ochre, cobalt, and warm alabaster backdrop washes behind the centered single-line charcoal-black (\#1B1E26) sans-serif tagline ``Monitor your live master mix right in the dock.'' \\
\textbf{Sem} & \textbf{S2-01} \textit{Cross-shot across Shots 1, 2, 3, and 6} (light desktop environment consistency): Across Shots 1, 2, 3 and 6 the diagonal cyan, yellow and pale pink wallpaper keeps its orientation, and title-bar controls, sidebars and rounded panels share a light desktop style. Compare bottom bars across Shots 2, 3 and 6 at normal scale for similar height, apps on the left and status icons on the right. Shot 1 changes its panel layout. & \textbf{S2-01} \textit{Cross-shot across Shots 1, 2, 3, and 6} (light audio desktop environment consistency): Across Shots 1, 2, 3 and 6 the diagonal terracotta coral, ochre amber and slate cobalt wallpaper keeps its orientation, and warm alabaster rounded title bars, sliders, sidebars and panels share a unified Solstice Studio OS style. Compare the full-width warm alabaster bottom taskbar across settled Shots 2, 3 and 6 at normal scale (and Shot 1 when using the unified bottom bar) for similar height, apps at screen left and status at screen right; allow Shot 1 to mirror the reference panel-layout switch and allow entrance and zoom to change visible bounds. \\
\textbf{Sem} & \textbf{S2-02} \textit{All 7 shots} (light/dark ratio and pure UI domain integrity): Every shot depicts a pure computer desktop interface or typographic demo card with no live-action people or extraneous scenes; Shots 1, 2, 3, 6, and 7 maintain the bright light-cyan/yellow/pink/white theme, with only Shot 4's dark desktop and Shot 5's pure-black word card providing dark contrast. & \textbf{S2-02} \textit{All seven shots, palette and subject consistency}: Show only desktop interfaces and type cards. Shots 1--3, 6 and 7 use the light alabaster, coral, ochre and cobalt theme, with mint, charcoal and crimson accents as specified. Only Shot 4 uses the dark slate-navy (\#23293A) studio wallpaper and Shot 5 the solid charcoal card. Allow shading, transparency and blur. \\
\textbf{Sem} & \textbf{S3-01} \textit{Shots 1, 5, 6, and 7} (primary copy and numeric readouts): Check ``Quarter past seven'', ``19:24'', the five entries from ``Widgets'' through ``more accessible.'', ``Timer'', the deep-red countdown, ``Refreshed timer widget'' and ``View the currently playing song in your panel.'' for correct spelling or digits, readable contrast and distinct, unbroken glyphs when displayed. Allow intentional fades, the brief menu overlap and the short final ``00:00:25''. & \textbf{S3-01} \textit{Shots 1, 5, 6, and 7} (primary copy and numeric readouts): Check ``Track 04 $\cdot$ Ready'', ``128 BPM'' above ``SESSION 09.23'', the five entries from ``Modules'' through ``stage ready.'', ``Cue Timer'', the crimson countdown, ``Updated cue timer module'' and ``Monitor your live master mix right in the dock.'' for correct spelling or digits, readable contrast and distinct, unbroken glyphs when displayed. Allow intentional fades, the brief menu overlap and the short final ``00:00:25''. \\
\textbf{Sem} & \textbf{S3-02} \textit{All 7 shots} (z-order occlusion and title-safe margins): All menus and popups obey strict z-ordering: context menus and secondary submenus always float cleanly above underlying windows and lists without inverse clipping, and Shot 4's dark file manager cleanly overlaps the lower-right wallpaper numerals; Shot 5's centered words and Shot 7's full-width sentence preserve balanced horizontal margins without edge clipping. & \textbf{S3-02} \textit{All 7 shots} (z-order occlusion and title-safe margins): All menus and popups obey strict z-ordering: Shot 1's two-tier context menus, Shot 2's overlapping October calendar card, and Shot 3's already-open Studio Launcher popup with its single-tier context menu always float cleanly above underlying windows without inverse clipping, and Shot 4's charcoal Master Vault window cleanly overlaps the lower-right warm-alabaster wallpaper lettering (solid or semi-transparent); Shot 5's centered words and Shot 7's full-width tagline preserve balanced horizontal margins without edge clipping. \\
\textbf{Sem} & \textit{(T2-specific check)} & \textbf{S1-D1} \textit{All 7 shots and every window/taskbar corner}: Complete removal of all reference desktop OS branding, theme visuals, and copy: zero occurrences anywhere of ``KDE'', ``Plasma'', ``Quarter past seven'', ``Night Color'', ``Filelight'', ``Display Configuration'', ``Widgets'', ``resizable'', ``more accessible.'', ``Refreshed timer widget'', or ``View the currently playing song in your panel.'', and zero residual cyan/yellow/pink diagonal ribbon wallpaper, beige sand-dune dark wallpaper, or blue world-map settings page. \\
\textbf{Sem} & \textit{(T2-specific check)} & \textbf{S2-D1} \textit{Shots 2, 3, 4, and 6} (audio settings windows, booking calendar, dark studio, and Cue Timer frames): Compare visible details with \textit{data.json}, \textit{copy.json}, and \textit{brand\_logo.svg}. Room Acoustics lists General, Desktop, Acoustics (selected), Audio, System, Accessibility and About in order. Show ``Acoustic Zone Floorplan'' and cobalt/mint Low-Frequency Damping and High-Frequency Damping sliders near halfway, the first slightly farther right (targets 55\% and 51\%). October runs Sunday through Saturday with 1 on Friday, 31 days and cobalt highlights on 5, 6, 13, 14, 19 and 20. Audio Routing shows 96 kHz, 128 samples and 2.7 ms. Master Vault has four mint folders (stems, masters, presets, impulse\_ir) and DSP Console shows mint logs including 96000 Hz and 24-bit. Check secondary labels where legible. Look for the segmented multicolor Spectrum ring with mint inner arc and central level bars. Cue Timer starts with charcoal ``00:00:04'' before menu overlap, resets to crimson ``00:00:30'', passes ``00:00:29'', shows ``00:00:28'' at title completion and ends on ``00:00:25''. Judge visible color and shape without pixel matching. \\
\textbf{Sem} & \textit{(T2-specific check)} & \textbf{S3-D1} \textit{Shots 1, 2, 3, 5, 6, and 7} (all primary replacement English copy frames): Check exact English copy. Shot 1 shows ``Track 04 $\cdot$ Ready'', then ``128 BPM'' above ``SESSION 09.23''. Shots 2--3 show ``Room Acoustics'', ``October'', ``Spectrum'' and ``Audio Routing''. Shot 5 displays ``Modules'', ``are'', ``scalable'', ``and'', ``stage ready.'' separately in order. Shot 6 shows ``October'', ``Cue Timer'' and ``Updated cue timer module''. Shot 7 reads ``Monitor your live master mix right in the dock.'' \\
\end{longtable}}